\documentclass[]{fairmeta}
\usepackage[utf8]{inputenc}
\usepackage[T1]{fontenc}
\usepackage{hyperref}
\usepackage{url}
\usepackage{booktabs}
\usepackage{array}
\usepackage{longtable}
\usepackage{amsfonts}
\usepackage{amsmath}
\usepackage{nicefrac}
\usepackage{microtype}
\usepackage{xcolor}
\usepackage{graphicx}
\usepackage{tikz}
\usetikzlibrary{arrows.meta,positioning,calc}
\usepackage{subcaption}
\usepackage{multirow}
\usepackage{makecell}
\usepackage[inline]{enumitem}
\usepackage{pifont}
\usepackage{adjustbox}
\usepackage{pdflscape}
\usepackage{colortbl}
\usepackage{listings}
\usepackage{placeins}
\usepackage{needspace}
\usepackage{float}
\usepackage[most]{tcolorbox}

\lstdefinestyle{promptcode}{
  basicstyle=\ttfamily\scriptsize,
  breaklines=true,
  breakatwhitespace=true,
  columns=fullflexible,
  keepspaces=true,
  showstringspaces=false,
  aboveskip=4pt,
  belowskip=2pt,
  tabsize=2,
  extendedchars=true,
  literate=
    {—}{{\textemdash}}1
    {–}{{\textendash}}1
    {…}{{\ldots}}1
    {‘}{{\textquotesingle}}1
    {’}{{\textquotesingle}}1
    {“}{{\textquotedblleft}}1
    {”}{{\textquotedblright}}1
}

\newtcolorbox{promptbox}[1]{
  enhanced,
  breakable,
  enlargepage=-32pt,
  colback=white,
  colframe=black,
  boxrule=1.2pt,
  arc=3pt,
  left=10pt,
  right=10pt,
  top=12pt,
  bottom=8pt,
  title={#1},
  fonttitle=\bfseries,
  coltitle=white,
  colbacktitle=black,
  attach boxed title to top left={
    xshift=10pt,
    yshift=-3mm
  },
  boxed title style={
    colback=black,
    colframe=black,
    arc=2pt,
    boxrule=0pt,
    left=6pt,
    right=6pt,
    top=2pt,
    bottom=2pt
  },
  fontupper=\small,
  before upper={\setlength{\parskip}{4pt}}
}

\newenvironment{promptitems}{\begin{itemize}[leftmargin=1.5em, itemsep=3pt, topsep=3pt]}{\end{itemize}}


\newcommand{\tracescope}{\textsc{TraceScope}}

\newcommand{\cmark}{\textcolor{green!70!black}{\ding{51}}}
\newcommand{\xmark}{\textcolor{red!70!black}{\ding{55}}}
\newcommand{\pmark}{\textcolor{orange!80!black}{\ding{108}}}
\newcommand{\hp}{\emph{H.~pylori}}

\hypersetup{pdftitle={TraceScope: Tracing Failures from Evidence to Decision in Upper-GI Endoscopy},
  pdfauthor={Zhenyu Yi, Jianwei Xu, Yue Hu, Qiang Hu, Sijing Li, Juntao Jiang, Zhongwei Qiu, Liang Huang, Jian Wu, Haochao Ying, Bin Lv, Ling Zhang}}

\title{\tracescope: Tracing Failures from Evidence to Decision in Upper-GI Endoscopy}

\author[1,3*]{Zhenyu Yi}
\author[1,4,6*\dagger]{Jianwei Xu}
\author[2,5]{Yue Hu}
\author[7]{Qiang Hu}
\author[6]{Sijing Li}
\author[6]{Juntao Jiang}
\author[1,4]{Zhongwei Qiu}
\author[2,5]{Liang Huang}
\author[6]{Jian Wu}
\author[6\dagger]{Haochao Ying}
\author[2,5\dagger]{Bin Lv}
\author[1,4\dagger]{Ling Zhang}

\affiliation[1]{DAMO Academy, Alibaba Group}
\affiliation[2]{Department of Gastroenterology, The First Affiliated Hospital of Zhejiang Chinese Medical University}
\affiliation[3]{Shanghai Jiao Tong University}
\affiliation[4]{Hupan Lab}
\affiliation[5]{Key Laboratory of Digestive Pathophysiology of Zhejiang Province, The First Affiliated Hospital of Zhejiang Chinese Medical University}
\affiliation[6]{Zhejiang University}
\affiliation[7]{Huazhong University of Science and Technology}

\contribution[*]{Equal contribution}
\contribution[\dagger]{Corresponding authors}

\metadata[Project page]{\url{https://scatteredrain.github.io/TraceScope/}}

\abstract{
Upper-gastrointestinal (upper-GI) endoscopy spans clinical tasks from local
visual assessment to examination-level interpretation and decision making.
During an examination, clinicians localize anatomy, identify abnormalities,
and characterize lesion attributes, while integrating distributed observations
to formulate reports, diagnostic impressions, and guideline-guided decisions.
These tasks require different scopes of visual evidence: local judgments rely
on compact, target-relevant views, whereas examination-level interpretation
requires integrating distributed and often redundant evidence across the
examination.
Recent endoscopic benchmarks have substantially broadened clinical task
coverage, yet task definition and evidence scope are still commonly evaluated
without systematic alignment.
To bridge this gap, we introduce \textbf{\tracescope{}}, a report-grounded
multimodal benchmark for upper-GI endoscopy.
Its main board contains 9{,}106 task-specific items from 4{,}893 examinations
and 70{,}386 item--frame references.
A shared clinical specification organizes six task families spanning site
recognition, abnormal findings, finding attributes, report generation,
diagnostic impression, and guideline reasoning.
For each task, the delivered visual context is matched to its evidence
requirements in clinical practice, ranging from compact, target-relevant views
to redundant examination-level evidence.
Across 22 multimodal models, the main board reveals a stage-selective
capability profile: performance on local readouts does not extend uniformly
to clinical composition, while reference-consistent reasoning remains
separable from exact guideline decisions.
Two complementary within-case analyses further show that selected multi-image
presentation consistently outperforms equal-count uniformly sampled video
input, while making guideline-sign polarity explicit yields the largest
positive fleet-level change along the clinical-state cascade.
Together, \textbf{\tracescope{}} aligns stage-resolved clinical evaluation
with task-appropriate evidence context, enabling interpretable
assessment of clinical capabilities across the upper-GI workflow and controlled
analysis of downstream decision sensitivity to visual and clinical information.
}

\begin{document}
\thispagestyle{firstheader}
\maketitle
\pagestyle{plain}

\section{Introduction}
\label{sec:intro}

Upper-gastrointestinal (upper-GI) endoscopy requires a sequence of linked
clinical capabilities rather than a single visual prediction.
During an examination, endoscopists localize observations across anatomical
stations, identify and characterize mucosal abnormalities, and organize
distributed observations into a findings report
\citep{yadlapati2025quality,areia2025performance}.
The resulting clinical evidence supports a diagnostic impression and, for
guideline-codified conditions, a reproducible grade or clinical decision,
as formalized by systems such as the Kyoto classification for
\hp{}-associated gastritis, the Los Angeles classification for esophagitis,
and the Paris classification for superficial neoplasia
\citep{kato2018endoscopic,wang2023establishment,lundell1999endoscopic,paris2003}.
This workflow spans local visual assessment, examination-level
synthesis, and rule-guided decision making.

These clinical tasks also place different demands on visual evidence.
Local findings and attributes can often be assessed from compact,
target-relevant views, whereas examination-level reporting and diagnosis
require integrating observations distributed across retained images or video.
The visual context therefore shapes the capabilities being assessed:
compact views emphasize local recognition, while examination-level evidence
additionally engages the identification, coverage, and integration of
relevant findings across views.
Aligning evidence scope with the clinical task makes these demands explicit,
enabling a more interpretable assessment of capabilities across stages.

Recent endoscopic benchmarks have substantially broadened clinical coverage,
from image-level question answering and disease assessment to anatomy,
findings, diagnosis, recommendations, and multi-stage reasoning
\citep{gautam2024kvasir,gautam2025kvasir,li2026gastric,
liu2025endobench,zhu2026gi,chen2026cer1},
while long-context medical benchmarks increasingly study evidence integration
over distributed or redundant procedural context
\citep{du2026medhorizon,yao2026medical}.
Together, these directions highlight two complementary dimensions of
evaluation: \emph{what} clinical capability is being tested and
\emph{what scope of evidence} is appropriate for that capability.
Their systematic alignment in upper-GI evaluation remains underexplored.

\begin{figure}[t]
\centering
\includegraphics[width=\textwidth]{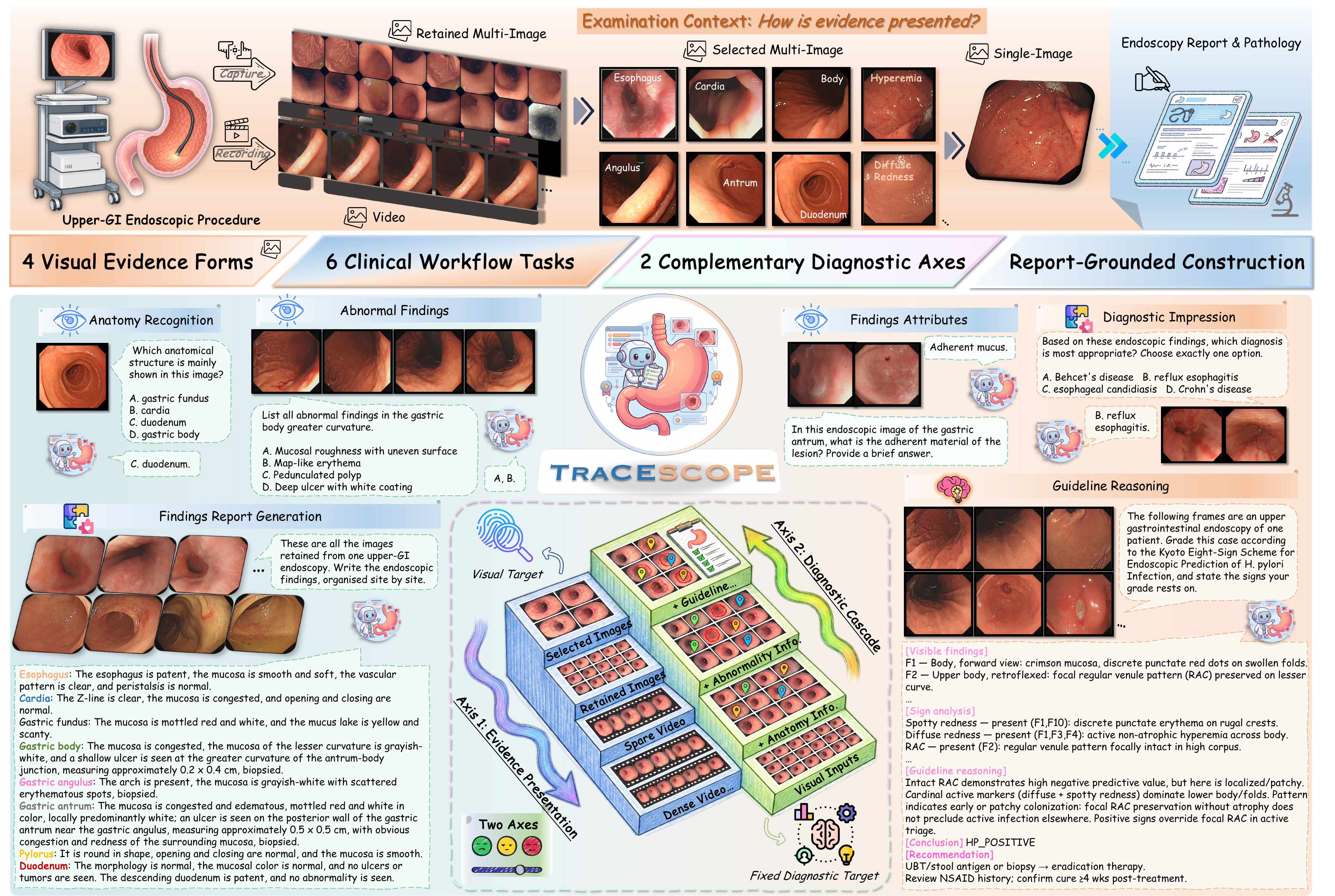}
\caption{\textbf{\tracescope{} overview.}
\emph{Top:} an upper-GI examination provides heterogeneous evidence contexts,
from video and retained image series to selected views, together with its
clinical report.
\emph{Center:} six task families span perception (T1--T3), examination-level
synthesis (T4--T5), and rule-guided decision making (T6).
\emph{Bottom:} two same-case diagnostic axes provide a complementary form of
tracing: Evidence Presentation varies how visual context reaches a fixed
diagnostic target, whereas Diagnostic Cascade keeps the images fixed and
progressively exposes clinical state and guideline information.
Canonical clinical units and evidence-grounded construction link source
records, task targets, and evaluation throughout the benchmark.}
\label{fig:overview}
\end{figure}

We introduce \tracescope{} at this intersection.
Its main board uses a shared upper-GI clinical specification to organize six
task families spanning perception, examination-level synthesis, and
rule-guided decision making, with task-specific evidence matched to the
clinical unit being evaluated.
This design provides a stage-resolved profile from local perception to
examination-level synthesis and rule-guided decisions.

Two complementary within-case diagnostic axes extend this profile through
controlled re-evaluation:
\emph{Evidence Presentation} varies how examination-level visual context
reaches a fixed diagnostic target, whereas \emph{Diagnostic Cascade} keeps
the visual evidence fixed and progressively makes clinical state and guideline
information explicit.
Accordingly, \emph{tracing} in \tracescope{} has two complementary forms:
localizing model strengths and failure patterns across clinically defined
stages, and probing how a fixed downstream decision responds to controlled
changes in its information interface.

\Needspace{72pt}
Our contributions are fourfold:

\noindent $\bullet$ \textbf{A task--evidence-aligned upper-GI benchmark.}
\tracescope{} contains 9{,}106 items from 4{,}893 examinations, spanning six clinical task families from local perception to
examination-level synthesis and guideline-based decisions,
with visual evidence matched to the demands of each task.

\noindent $\bullet$ \textbf{Report- and evidence-grounded construction.}
A shared clinical specification normalizes report-derived concepts, verifies
visual support where required, and aligns the same canonical clinical units
across item construction and evaluation.

\noindent $\bullet$ \textbf{Controlled diagnostic axes.}
Two within-case analyses hold the diagnostic target fixed while
varying visual evidence presentation or supplied clinical state,
revealing how evidence organization and clinical information
shape downstream diagnostic decisions.

\noindent $\bullet$ \textbf{Model and physician evaluation.}
Across 22 MLLMs and a blinded physician reference, \tracescope{} reveals
stage-selective performance, with local-task advantages not extending
uniformly to clinical composition and reference-consistent reasoning
remaining separable from exact guideline decisions.
The paired analyses further show that selected visual presentation provides
an advantage beyond input count, while explicit guideline-sign polarity
produces the largest gain along the clinical-state cascade.

\begin{table*}[t]
\centering
\caption{\textbf{Comparison with representative multimodal benchmarks.} \emph{Scale} uses native units; pairs give images/questions, except MedHorizon (videos/questions; 759 h) and \tracescope{} (examinations/items). \emph{Task Fam.} denotes top-level tasks. I/MI/V = single image/multi-image/video. \emph{Clin. Stages}, \emph{Reason. Ref.}, \emph{Guideline}, \emph{Ctrl. Dx.}, and \emph{Human Ref.} denote clinical reporting or decision stages, reasoning reference, guideline target, controlled diagnostic re-evaluation, and clinician reference. \cmark/\pmark/\xmark{} = fully / partially / not supported. $^{\sharp}$ denotes an endoscopic subset.}
\label{tab:benchmark_comparison}
\vspace{2pt}
\setlength{\tabcolsep}{3.0pt}
\renewcommand{\arraystretch}{1.12}
\resizebox{\textwidth}{!}{%
\begin{tabular}{@{}l l c c c c c c c@{}}
\toprule
\textbf{Benchmark} & \textbf{Scale} & \makecell{\textbf{Task}\\\textbf{Fam.}} & \makecell{\textbf{Evidence}\\\textbf{Context}} & \makecell{\textbf{Clin.}\\\textbf{Stages}} & \makecell{\textbf{Reason.}\\\textbf{Ref.}} & \textbf{Guideline} & \makecell{\textbf{Ctrl.}\\\textbf{Dx.}} & \makecell{\textbf{Human}\\\textbf{Ref.}} \\
\midrule
OmniMedVQA~\citep{hu2024omnimedvqa} {\scriptsize (Endo.$^{\sharp}$)} & 1.88K samples & 3 & I & \xmark & \xmark & \xmark & \xmark & \xmark \\
GMAI-MMBench~\citep{chen2024gmai} {\scriptsize (Endo.$^{\sharp}$)} & 3.75K samples & 7 & I & \xmark & \xmark & \xmark & \xmark & \xmark \\
Kvasir-VQA~\citep{gautam2024kvasir} {\scriptsize (GS/CS)} & 6.5K/58.8K & 6 & I & \xmark & \xmark & \xmark & \xmark & \xmark \\
Kvasir-VQA-x1~\citep{gautam2025kvasir} {\scriptsize (GS/CS)} & 6.5K/159.5K & 18 & I & \xmark & \pmark & \xmark & \pmark & \xmark \\
COLON-X~\citep{ji2025colon} {\scriptsize (CS)} & 212.7K/1.10M & 18 & I & \cmark & \pmark & \pmark & \pmark & \xmark \\
EndoBench~\citep{liu2025endobench} {\scriptsize (GS/CS/CE/SE)} & 6.83K VQA & 12 & I & \cmark & \xmark & \pmark & \pmark & \cmark \\
CE-Bench~\citep{chen2026cer1} {\scriptsize (CE)} & 502.1K VQA & \makecell{5} & I/V & \pmark & \cmark & \xmark & \xmark & \cmark \\
GI-Bench~\citep{zhu2026gi} {\scriptsize (GS/CS)} & 947/4.74K & 5 & I & \cmark & \xmark & \pmark & \xmark & \cmark \\
MedHorizon~\citep{du2026medhorizon} {\scriptsize (SE/CS/CE/US)} & 340/1.25K & 13 & V & \pmark & \xmark & \xmark & \pmark & \xmark \\
\midrule
\rowcolor[HTML]{E8F6F3}
\textbf{\tracescope{}} {\scriptsize \textbf{(GS, upper-GI)}} & \textbf{4.89K/9.11K} & \textbf{6} & \textbf{I/MI/V} & \cmark & \cmark & \cmark & \cmark & \cmark \\
\bottomrule
\end{tabular}}
\end{table*}

\section{Related work}
\label{sec:related}

\paragraph{Medical and endoscopic benchmarks.}
Medical multimodal benchmarks range from broad cross-specialty evaluation,
such as OmniMedVQA~\citep{hu2024omnimedvqa} and
GMAI-MMBench~\citep{chen2024gmai}, to endoscopy-specific test beds.
Kvasir-VQA and Kvasir-VQA-x1
\citep{gautam2024kvasir,gautam2025kvasir} focus on image-level question
answering and robustness, while Gastric-X~\citep{li2026gastric} targets
multimodal gastric-cancer assessment.
Recent endoscopic benchmarks substantially expand clinical task
coverage. EndoBench~\citep{liu2025endobench} spans multiple endoscopic scenarios
and visual prompting granularities, while GI-Bench~\citep{zhu2026gi} evaluates
multiple dimensions of clinical competence through image-based questions.
CE-Bench~\citep{chen2026cer1} studies multi-stage capsule-endoscopy reasoning.
\tracescope{} addresses a complementary evaluation problem: whether each
clinical task is assessed under the visual evidence appropriate to its
objective. It connects local findings, examination-level reporting,
diagnostic impressions, and guideline-based decisions through shared
clinical concepts and task-specific evidence requirements.

\paragraph{Distributed evidence and clinical process.}
Multi-image benchmarks such as MuirBench~\citep{wang2025muirbench} and
MIOH~\citep{min2026fine} study how models integrate information across views
and changing image counts.
PhenoMIL~\citep{yi2026learning} studies examination-level \hp{} diagnosis
using multiple-instance learning and limited phenotype-level annotations.
Medical benchmarks extend this setting toward more distributed clinical
evidence: MedThinkVQA~\citep{yao2026medical} considers case-level integration,
while MedHorizon~\citep{du2026medhorizon} evaluates long procedures in which
relevant observations are embedded within broader visual context.
A related line makes intermediate clinical reasoning itself part of the
evaluation.
DrVD-Bench~\citep{zhou2026drvd} and
M3CoTBench~\citep{jiang2026m3cotbench} expose reasoning stages,
MedCalc-Bench~\citep{khandekar2024medcalc} attributes errors to reasoning
components, and MedChain~\citep{liu2026medchain} and
MTBBench~\citep{vasilev2026mtbbench} evaluate decisions as clinical
information progressively unfolds.
Together, these studies highlight two complementary aspects of multimodal
evaluation: how evidence is distributed and presented, and how clinical
decisions change as relevant information becomes available.

Beyond input modality and task coverage,
\tracescope{} jointly specifies the clinical target, admissible evidence scope,
and scoring unit (Table~\ref{tab:benchmark_comparison}). Its two within-case
diagnostic axes extend stage-wise evaluation with matched comparisons of
the same decision under different visual presentations or supplied clinical
information.

\section{The \tracescope{} Benchmark}
\label{sec:benchmark}

\begin{figure}[t]
\centering
\includegraphics[width=\textwidth]{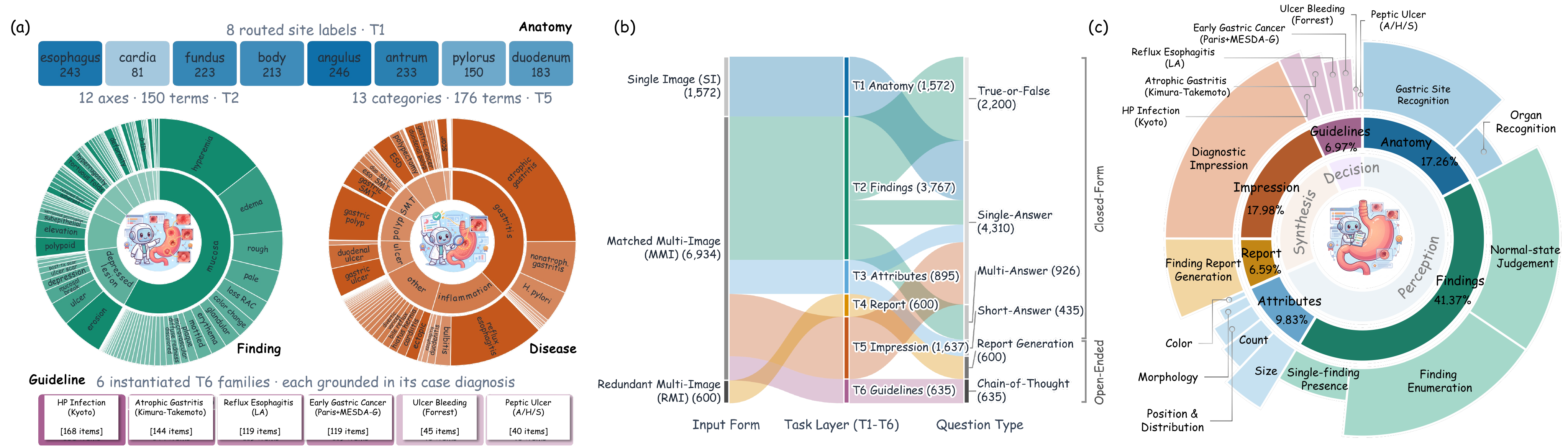}
\caption{\textbf{Clinical specification and task organization.}
(a) A shared taxonomy connects anatomy, finding, and disease vocabularies to
six instantiated guideline families.
(b) T1--T6 span task-appropriate input forms and structured or open-ended
responses.
(c) The resulting task families and subcategories compose the 9{,}106-item
main board.}
\label{fig:stats_combined}
\end{figure}

\tracescope{} organizes upper-GI evaluation along two complementary
dimensions: the clinical capability being tested and the evidence context
appropriate to that capability.
Its six-task main board provides a stage-resolved view of upper-GI
interpretation and decision making, grounded in retained visual evidence,
contemporaneous reports, and normalized clinical concepts from the source
examinations.
A shared clinical specification aligns the target space, admissible evidence,
response form, and scoring unit for each task.

\label{sec:data}

Each source examination links retained endoscopic frames with its associated
clinical report, preserving provenance from report statements and visual
evidence to the derived benchmark targets.
From 4{,}893 distinct examinations, the main board comprises 9{,}106
task-specific items and 70{,}386 item--frame references.
Because the same frame may support multiple clinical questions, frame
references are counted at the item level, while the visual input delivered to
a model follows the serving configuration of the corresponding task.
Each item retains the information needed for reproducible evaluation,
including its examination, task, input form, normalized target, report
provenance, and evidence links.
The two diagnostic axes draw eligible examinations from the same cohort under
separate paired protocols and are not included in the 9{,}106-item main-board
count.

\subsection{Clinical specification and task families}
\label{sec:terminology}
\label{sec:tasks}

\tracescope{} defines a shared clinical specification over anatomy, findings, attributes, diagnostic impressions, and guideline-governed decisions (Figure~\ref{fig:stats_taxonomy}). Eight standardized upper-GI stations define T1 labels and route visual evidence. The finding vocabulary maps 1{,}079 surface aliases to 150 canonical descriptors across 12 attribute axes, supplying T2 and T3 targets and the clinical units recovered from T4 reports. The disease vocabulary distinguishes image-compatible impressions from pathology-only conclusions; T5 realizes 96 top-level labels, including 79 multiple-choice targets. These vocabularies operationalize the national endoscopy standard~\citep{zhang2020csde} and international Minimal Standard Terminology~\citep{aabakken2009minimal}.

Clinicians validate the clinical vocabulary and its cross-walks between source expressions and canonical concepts. They also specify family-specific guideline cards covering applicability, observable signs and their polarity, legal grades or decisions, quantitative criteria, and associated actions. T6 instantiates six guideline families. Figure~\ref{fig:stats_guideline} maps these families to their signs, findings, interpretation bands, and actions. The cards constrain construction and deterministic checking.

The six task families span three broad forms of clinical capability---%
\emph{Perception} (T1--T3), \emph{Synthesis} (T4--T5), and \emph{Decision} (T6):
\begin{itemize}[leftmargin=*,itemsep=1pt,topsep=2pt]
    \item \textbf{T1: anatomy recognition} identifies a standardized anatomical station from one frame.
    \item \textbf{T2: abnormal findings} tests normal-state judgment, single-finding presence, and finding enumeration from matched frames. Finding enumeration uses single-choice and select-all questions.
    \item \textbf{T3: finding attributes} predicts categorical or quantitative properties such as number, size, distribution, morphology, and color.
    \item \textbf{T4: findings-report generation} organizes examination-level evidence into a site-indexed report.
    \item \textbf{T5: diagnostic impression} selects an image-compatible impression from the disease vocabulary.
    \item \textbf{T6: guideline-grounded reasoning} derives signs, grade or score, conclusion, and recommendation under a named guideline.
\end{itemize}

Appendix~\ref{app:dataset} defines the task forms, clinical vocabularies, and construction sources.

Evidence scope follows the clinical unit being evaluated.
T1 uses a single image; T2 and T3 use compact matched evidence; T4 uses a
redundant examination-level image set; and T5 and T6 use matched
examination-level evidence.
The benchmark therefore spans controlled local perception and more
compositional examination-level tasks rather than imposing one visual
context on every clinical stage.
Matching admissible evidence to each task reduces ambiguity
between insufficient visual context and a failure in the clinical capability
being assessed. Examination-level tasks retain evidence identification:
T4 requires recovering distributed findings from redundant images, while
T6 requires identifying guideline-relevant signs and attributing them to
supporting frames.
Outputs include binary and single-choice responses, select-all sets, open
quantitative answers, reports, and reasoning chains.
The same clinical specification defines the target space for construction
and evaluation.
Figure~\ref{fig:stats_combined} connects the clinical taxonomy, task inputs and outputs, and benchmark composition.

\begin{figure}[t]
\centering
\includegraphics[width=\textwidth]{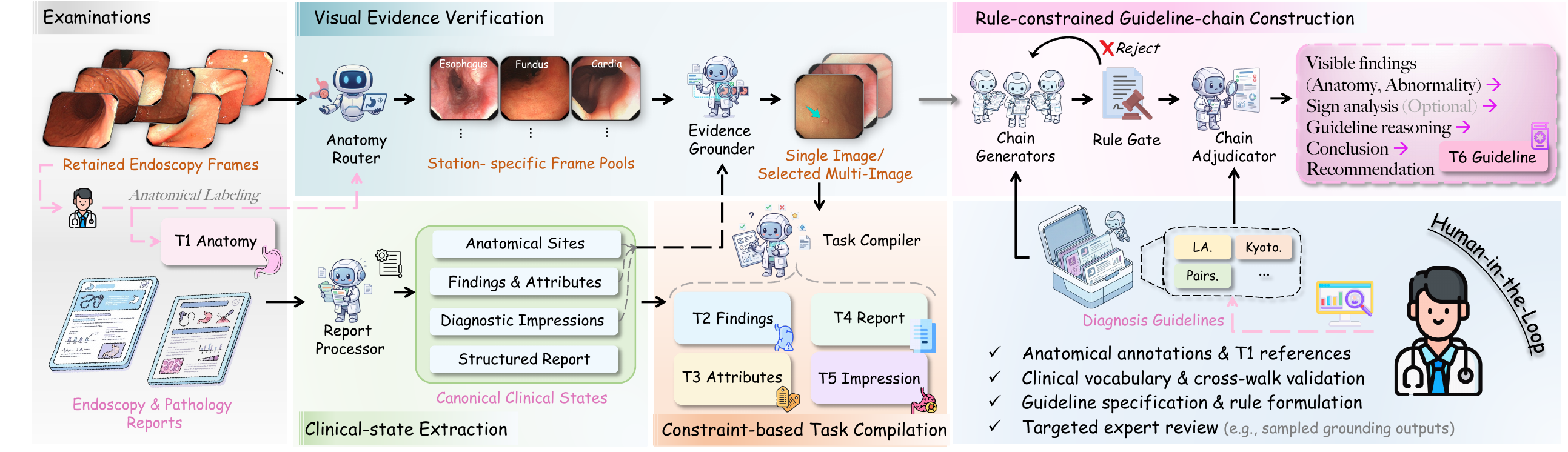}
\caption{\textbf{The \tracescope{} Multi-Agent Construction Engine.} Physician-annotated frames supply T1 items, and physician labels supervise the Anatomy Router. The Report Processor maps source reports into clinician-validated vocabularies; the Evidence Grounder checks visual support, and the Task Compiler produces T2--T5. Clinician-specified guideline cards and decision rules constrain the T6 branch, which combines Chain Generators, a deterministic Rule Gate, and a Chain Adjudicator. Clinical experts review sampled grounding outputs.}
\label{fig:pipeline}
\end{figure}

\subsection{Evidence-grounded benchmark construction}
\label{sec:construction}

The clinical specification defines what each task can ask; the construction
pipeline then binds each target to its source record and admissible evidence. T1 is selected directly from physician-annotated frames. For T2, T3 and T5, we normalize reports, route frames, and verify task-relevant visual claims before compiling eligible items. For T6, cited observations and family-specific clinical criteria form a separate reasoning branch (Figure~\ref{fig:pipeline}).

\paragraph{Clinical-state extraction.}
The \emph{Report Processor} segments findings by anatomical site, preserves negation and quantitative attributes, and maps context-dependent findings and impressions into constrained schemas. Closed vocabularies and validated cross-walks bind each mention to a canonical concept and its source field. Endoscopic impressions and pathology conclusions retain their distinct source identities. The output is a canonical clinical state anchored to the report.

\paragraph{Visual evidence verification.}
Physician annotations provide T1 reference labels directly and supervise the anatomical classifier used by the \emph{Anatomy Router} to assign retained frames to eight station-specific pools. The \emph{Evidence Grounder} compares a report-derived candidate with routed frames, records visual support, and ranks supporting evidence. A report-derived concept enters a visually grounded task only when the referenced frames satisfy its support policy: T2 requires support for the finding claim, T3 requires the queried attribute to be visually determinable, and T5 requires evidence compatible with the endoscopic impression. Appendix~\ref{app:engine} details T6 chain generation and adjudication.

\paragraph{Constraint-based task compilation.}
The \emph{Task Compiler} instantiates T2--T5 question stems, option order, response forms, and clinically adjacent distractors through seeded deterministic templates. It checks record integrity, evidence linkage, answer-space membership, and quantitative semantics before an item enters the benchmark. Models assist clinical-state extraction and evidence verification; final T2--T5 item instantiation follows the controlled specification and templates.

\paragraph{Guideline-chain construction.}
For each T6 case, independent \emph{Chain Generators} receive the same routed frames, clinical state, executable guideline card, answer space, and requested reasoning layers. They connect cited observations to sign states and interpret them under the card, with the recorded grade or pathology outcome anchoring the conclusion.

The deterministic \emph{Rule Gate} checks applicability, cited-frame existence, anatomical compatibility, legal outputs, arithmetic where defined, and coherence between sign analysis and conclusion. It rejects invalid derivations and identifies disagreements among surviving chains. The \emph{Chain Adjudicator} revisits disputed signs in the cited frames and retains, demotes, or drops each claim. A case is instantiated as a T6 item when generation, rule checking, and evidence-level adjudication produce an admissible reference chain. Each item retains a canonical target, evidence links, and a reasoning path from observation to clinical conclusion. Appendix~\ref{app:dataset} details construction sources, prompts, and validation.

\subsection{Specification-aligned evaluation}
\label{sec:evaluation_interface}

Construction and evaluation share the same clinical specification.
A report concept maps to a canonical identifier, the Task Compiler
instantiates a target in that answer space, and evaluation recovers the same
clinical unit from a model output.
Closed-form tasks use exact or set-based agreement, while quantitative
attributes use unit-aware numeric matching.

For the two compositional generative tasks, evaluation separates clinical
content from surface wording.
T4 requires identifying and organizing findings distributed
across redundant examination images. Anatomical coverage, canonical finding
recovery, unsupported content, and the SEFR rubric capture complementary
aspects of report completeness and clinical consistency.
T6 requires identifying guideline-relevant observations, citing supporting
frames, and connecting clinical signs to rule-guided decisions. Exact grade
or diagnosis agreement and the ELRC rubric assess the resulting decision
and reasoning against fixed references. Lexical and embedding similarities
are retained as wording-sensitive controls.
Appendix~\ref{app:evalprotocol} specifies the populations, parsers, rubrics,
and scoring procedures.

\section{Complementary Diagnostic Axes}
\label{sec:axes}

The six-task main board traces where model strengths and failure signatures
appear across clinically defined stages under task-appropriate evidence.
The two diagnostic axes provide a complementary within-case view: they hold
the examination, downstream target, answer space, and scoring rule fixed
while varying one information interface at a time.
\emph{Evidence Presentation} changes how examination-level visual context is
selected and delivered, whereas \emph{Diagnostic Cascade} keeps the images
fixed and progressively makes clinical state and guideline information
explicit.
These repeated conditions are analyzed separately from the 9{,}106
main-board items.

\paragraph{Evidence Presentation.}
Among the benchmark examinations, 193 retain video-level evidence suitable
for controlled multi-presentation evaluation.
For each examination, one fixed four-choice T5 diagnostic-impression question
is evaluated under five primary presentations: \emph{Selected Multi-Image},
\emph{Retained Multi-Image}, and uniformly sampled video-frame presentations
at 128, 256, and 512 frames (\emph{Video-128}, \emph{Video-256}, and
\emph{Video-512}).
The question, options, reference impression, prompt structure, and scoring
rule remain unchanged; only the delivered visual context varies.
Diagnostic-impression accuracy is the primary endpoint.
Two auxiliary count controls separate presentation from visual-input
quantity: \emph{Video-Match-N} matches the number of selected images for each
examination, whereas \emph{Video-Dense-N} matches the retained-image count.
A parallel automatic-selection control uses a
question-and-option-guided BiomedCLIP selector with maximal marginal relevance
(MMR) over retained examination images. It matches each case's Selected
image count without accessing reference impressions or ground-truth labels;
the diagnostic question and scoring remain fixed.
This axis therefore probes how stable the same diagnosis remains as visual
context becomes broader and less selected.

\paragraph{Diagnostic Cascade.}
Among the main-board examinations, the second axis uses 1{,}220 with usable endoscopic images and
pathology-verified \hp{} labels (459 positive and 761 negative).
Each case is evaluated under five cumulative states: \emph{Images};
\emph{+ Anatomy}; \emph{+ Findings}; \emph{+ Sign Polarity}; and
\emph{+ Decision Threshold}.
Anatomical locations come from the physician-supervised Anatomy Router.
Findings and sign states are assembled from report extraction with targeted
clinician annotations and checks during guideline-chain construction. The
later states expose sign polarity and a clinician-specified decision rule:
infection is predicted when infection-associated signs outnumber
infection-negative signs by at least two.
Images, question, pathology-backed target, answer space, prompt structure,
and scoring rule remain fixed.
The four adjacent transitions therefore probe how the same decision responds
as information moves from anatomical and finding observations to guideline
semantics and an explicit rule boundary.
Balanced accuracy summarizes each state, while Cohen's $\kappa$ is the
primary chance-corrected endpoint for paired transitions.
A matched $2\times2$ ablation crosses the presence of sign-polarity
and decision-rule information while holding images, anatomical context, and
finding descriptions fixed; alternative information pathways are specified
in Appendix~\ref{app:harness}.
Panel composition, input delivery, and paired statistics are detailed in
Appendices~\ref{app:dataset} and~\ref{app:evalprotocol}.

\section{Experiments and results}
\label{sec:results}
\begin{table*}[t]
\renewcommand{\arraystretch}{1.1}
\centering
\caption{\textbf{Stage-resolved main-board results on \tracescope{}.} Header counts give task items; metric definitions and eligible populations appear in Appendix~\ref{app:rubrics}. Darker shading and bold mark stronger and best deterministic scores. \emph{Random} is matched chance, and the physician row is a separate reader-study reference.}
\label{tab:maincompact}
\begin{adjustbox}{width=1\linewidth}
\scriptsize
\setlength{\tabcolsep}{1.4pt}
\begin{tabular}{lccccccccccccccccccc}
\toprule
\multirow{3}{*}{\textbf{Model}} & \multicolumn{2}{c}{\textbf{Anatomy} (1{,}572)} & \multicolumn{4}{c}{\textbf{Findings} (3{,}767)} & \multicolumn{5}{c}{\textbf{Attributes} (895)} & \multicolumn{5}{c}{\textbf{Report} (600)} & \multicolumn{1}{c}{\textbf{Impression} (1{,}637)} & \multicolumn{2}{c}{\textbf{Guidelines} (635)} \\
\cmidrule(l){2-3}\cmidrule(l){4-7}\cmidrule(l){8-12}\cmidrule(l){13-17}\cmidrule(l){18-18}\cmidrule(l){19-20}
 & \emph{Gastric Site} & \emph{Organ} & \emph{Normal} & \emph{Presence} & \multicolumn{2}{c}{\emph{Finding Enumeration}} & \emph{Size} & \emph{Count} & \emph{Pos./Dist.} & \emph{Morph.} & \emph{Color} & \multicolumn{5}{c}{\emph{Findings Report}} & \emph{Impr.} & \multicolumn{2}{c}{\emph{Reasoning}} \\
\cmidrule(lr){6-7}\cmidrule(lr){13-17}\cmidrule(lr){19-20}
 & Acc & Acc & Acc & Acc & MCQ-S Acc & MCQ-M Ex & MRA & MRA & Acc & Acc & Acc & Site Cov. & Find. Rec. & R-L & $\mathrm{BS}_{\mathrm{bio}}$ & SEFR$^J$ & Acc & Grade Acc. & ELRC$^J$ \\
\midrule
\textit{random} & 0.250 & 0.250 & 0.500 & 0.500 & 0.252 & 0.067 & - & - & 0.252 & 0.250 & 0.250 & - & - & - & - & - & 0.251 & - & - \\
\textit{physician (subset)} & 1.000 & 1.000 & 0.943 & 0.947 & 1.000 & 0.600 & 0.638 & 0.836 & 0.800 & 0.800 & 1.000 & 0.988 & 0.540 & 0.484 & 0.846 & 0.702 & 0.867 & 0.600 & 0.659 \\
\midrule
\rowcolor[HTML]{F1FEFE}
\multicolumn{20}{c}{\bfseries\itshape Proprietary MLLMs} \\
\midrule
GPT-5.4 & \cellcolor[HTML]{E0F2F1}0.449 & \cellcolor[HTML]{B8E2DE}0.690 & \cellcolor[HTML]{9FD8D2}0.882 & \cellcolor[HTML]{98D5CF}0.923 & \cellcolor[HTML]{B4E0DC}0.576 & \cellcolor[HTML]{C0E5E2}0.152 & \cellcolor[HTML]{C0E5E2}0.274 & \cellcolor[HTML]{C1E6E2}0.452 & \cellcolor[HTML]{C1E6E2}0.573 & \cellcolor[HTML]{D1ECEA}0.432 & \cellcolor[HTML]{E0F2F0}0.508 & \cellcolor[HTML]{AEDED9}0.804 & \cellcolor[HTML]{D5EEEC}0.301 & \cellcolor[HTML]{C6E8E4}0.148 & \cellcolor[HTML]{D7EFEC}0.715 & \cellcolor[HTML]{B9E2DE}0.484 & \cellcolor[HTML]{D7EFEC}0.487 & \cellcolor[HTML]{B2DFDB}0.318 & \cellcolor[HTML]{A2D9D4}0.619 \\
Claude Opus 4.7 & \cellcolor[HTML]{B1DFDB}0.661 & \cellcolor[HTML]{92D2CC}\textbf{0.857} & \cellcolor[HTML]{92D2CC}\textbf{0.919} & \cellcolor[HTML]{97D4CF}0.925 & \cellcolor[HTML]{B5E1DD}0.573 & \cellcolor[HTML]{C2E6E2}0.150 & \cellcolor[HTML]{C5E7E4}0.255 & \cellcolor[HTML]{EDF7F6}0.135 & \cellcolor[HTML]{92D2CC}\textbf{0.670} & \cellcolor[HTML]{92D2CC}\textbf{0.551} & \cellcolor[HTML]{B2E0DB}0.646 & \cellcolor[HTML]{9ED7D2}0.888 & \cellcolor[HTML]{BAE3DF}0.397 & \cellcolor[HTML]{BFE5E1}0.153 & \cellcolor[HTML]{D8EFED}0.715 & \cellcolor[HTML]{92D2CC}0.532 & \cellcolor[HTML]{F2FAF9}0.399 & \cellcolor[HTML]{92D2CC}\textbf{0.378} & \cellcolor[HTML]{92D2CC}0.655 \\
Gemini 3.8 Flash & \cellcolor[HTML]{92D2CC}\textbf{0.765} & \cellcolor[HTML]{98D5CF}0.833 & \cellcolor[HTML]{9AD6D0}0.897 & \cellcolor[HTML]{9BD6D0}0.908 & \cellcolor[HTML]{ABDCD8}0.599 & \cellcolor[HTML]{92D2CC}\textbf{0.200} & \cellcolor[HTML]{D6EEEC}0.178 & \cellcolor[HTML]{EAF6F5}0.153 & \cellcolor[HTML]{92D2CC}\textbf{0.670} & \cellcolor[HTML]{AFDEDA}0.503 & \cellcolor[HTML]{D7EFEC}0.538 & \cellcolor[HTML]{92D2CC}\textbf{0.945} & \cellcolor[HTML]{CBEAE7}0.339 & \cellcolor[HTML]{C2E6E3}0.151 & \cellcolor[HTML]{D0ECE9}0.720 & \cellcolor[HTML]{B5E1DC}0.489 & \cellcolor[HTML]{A1D8D3}0.605 & \cellcolor[HTML]{9BD6D1}0.362 & \cellcolor[HTML]{A2D9D4}0.618 \\
\midrule
\rowcolor[HTML]{E3FDFD}
\multicolumn{20}{c}{\bfseries\itshape General-purpose MLLMs} \\
\midrule
InternVL3.5-8B & \cellcolor[HTML]{E9F6F5}0.401 & \cellcolor[HTML]{F3FAF9}0.312 & \cellcolor[HTML]{DFF2F0}0.642 & \cellcolor[HTML]{99D5D0}0.917 & \cellcolor[HTML]{C4E7E3}0.534 & \cellcolor[HTML]{CBEAE7}0.138 & \cellcolor[HTML]{D7EFEC}0.174 & \cellcolor[HTML]{D9EFED}0.282 & \cellcolor[HTML]{D6EEEC}0.519 & \cellcolor[HTML]{ECF7F6}0.362 & \cellcolor[HTML]{C3E7E3}0.600 & \cellcolor[HTML]{C9E9E6}0.640 & \cellcolor[HTML]{C9E9E6}0.347 & \cellcolor[HTML]{A7DBD6}0.171 & \cellcolor[HTML]{CAE9E6}0.723 & \cellcolor[HTML]{CAE9E6}0.458 & \cellcolor[HTML]{DDF1EF}0.470 & \cellcolor[HTML]{B5E1DD}0.311 & \cellcolor[HTML]{D6EEEC}0.469 \\
InternVL3.5-14B & \cellcolor[HTML]{DCF0EF}0.475 & \cellcolor[HTML]{FCFEFE}0.192 & \cellcolor[HTML]{A2D9D3}0.874 & \cellcolor[HTML]{9AD6D0}0.911 & \cellcolor[HTML]{A9DCD7}0.604 & \cellcolor[HTML]{A7DBD6}0.179 & \cellcolor[HTML]{92D2CC}\textbf{0.477} & \cellcolor[HTML]{E0F2F1}0.227 & \cellcolor[HTML]{C9E9E6}0.553 & \cellcolor[HTML]{E1F3F1}0.395 & \cellcolor[HTML]{B8E2DE}0.631 & \cellcolor[HTML]{E3F3F2}0.455 & \cellcolor[HTML]{F2FAF9}0.156 & \cellcolor[HTML]{CCEAE7}0.143 & \cellcolor[HTML]{E4F4F2}0.707 & \cellcolor[HTML]{CFEBE8}0.451 & \cellcolor[HTML]{DDF1EF}0.469 & \cellcolor[HTML]{ADDED9}0.327 & \cellcolor[HTML]{D1ECE9}0.485 \\
MiniCPM-V-4.5 (8B) & \cellcolor[HTML]{DFF2F0}0.456 & \cellcolor[HTML]{FCFEFE}0.185 & \cellcolor[HTML]{BDE4E0}0.782 & \cellcolor[HTML]{95D4CE}0.935 & \cellcolor[HTML]{E3F3F2}0.432 & \cellcolor[HTML]{CAE9E6}0.140 & \cellcolor[HTML]{ACDDD8}0.365 & \cellcolor[HTML]{BBE3DF}0.500 & \cellcolor[HTML]{EBF7F6}0.453 & \cellcolor[HTML]{F0F9F8}0.346 & \cellcolor[HTML]{F0F9F8}0.435 & \cellcolor[HTML]{B8E2DE}0.746 & \cellcolor[HTML]{B7E1DD}0.409 & \cellcolor[HTML]{C4E7E4}0.149 & \cellcolor[HTML]{E1F3F1}0.709 & \cellcolor[HTML]{D8EFED}0.435 & \cellcolor[HTML]{CEEBE8}0.509 & \cellcolor[HTML]{BBE3DF}0.299 & \cellcolor[HTML]{DEF1F0}0.438 \\
Qwen3-VL-4B & \cellcolor[HTML]{F1F9F8}0.346 & \cellcolor[HTML]{FDFEFE}0.181 & \cellcolor[HTML]{B7E2DE}0.802 & \cellcolor[HTML]{ABDDD8}0.834 & \cellcolor[HTML]{C0E5E2}0.543 & \cellcolor[HTML]{DEF1F0}0.112 & \cellcolor[HTML]{C8E8E5}0.243 & \cellcolor[HTML]{C3E6E3}0.443 & \cellcolor[HTML]{D4EEEB}0.524 & \cellcolor[HTML]{D4EDEB}0.427 & \cellcolor[HTML]{A6DBD6}0.677 & \cellcolor[HTML]{DBF0EE}0.518 & \cellcolor[HTML]{D7EFEC}0.294 & \cellcolor[HTML]{CEEBE8}0.142 & \cellcolor[HTML]{DCF1EF}0.712 & \cellcolor[HTML]{E9F6F5}0.401 & \cellcolor[HTML]{D1ECEA}0.503 & \cellcolor[HTML]{C0E5E1}0.289 & \cellcolor[HTML]{E4F4F3}0.413 \\
Qwen3-VL-8B & \cellcolor[HTML]{F4FAFA}0.322 & \cellcolor[HTML]{F9FDFC}0.235 & \cellcolor[HTML]{C7E8E5}0.746 & \cellcolor[HTML]{97D4CE}0.927 & \cellcolor[HTML]{C3E6E3}0.537 & \cellcolor[HTML]{D0ECE9}0.132 & \cellcolor[HTML]{DCF0EE}0.155 & \cellcolor[HTML]{CCEAE7}0.374 & \cellcolor[HTML]{CFEBE9}0.539 & \cellcolor[HTML]{D4EDEB}0.427 & \cellcolor[HTML]{A6DBD6}0.677 & \cellcolor[HTML]{D4EDEB}0.567 & \cellcolor[HTML]{D9EFED}0.286 & \cellcolor[HTML]{DFF2F0}0.126 & \cellcolor[HTML]{CDEAE8}0.721 & \cellcolor[HTML]{DFF2F0}0.423 & \cellcolor[HTML]{A2D9D4}0.603 & \cellcolor[HTML]{C4E7E4}0.278 & \cellcolor[HTML]{E3F4F2}0.416 \\
Qwen3-VL-32B & \cellcolor[HTML]{F2F9F9}0.339 & \cellcolor[HTML]{DEF2F0}0.477 & \cellcolor[HTML]{9BD6D1}0.893 & \cellcolor[HTML]{94D3CD}0.941 & \cellcolor[HTML]{A9DCD7}0.602 & \cellcolor[HTML]{D1ECEA}0.131 & \cellcolor[HTML]{BAE3DF}0.301 & \cellcolor[HTML]{C0E5E2}0.462 & \cellcolor[HTML]{B7E1DD}0.597 & \cellcolor[HTML]{AFDEDA}0.503 & \cellcolor[HTML]{A0D8D3}0.692 & \cellcolor[HTML]{ACDDD8}0.815 & \cellcolor[HTML]{A9DCD7}0.453 & \cellcolor[HTML]{CBEAE7}0.144 & \cellcolor[HTML]{CAE9E6}0.723 & \cellcolor[HTML]{DDF1EF}0.425 & \cellcolor[HTML]{A2D9D4}0.602 & \cellcolor[HTML]{BFE5E1}0.291 & \cellcolor[HTML]{C7E8E5}0.517 \\
Qwen3.5-4B & \cellcolor[HTML]{F0F9F8}0.349 & \cellcolor[HTML]{BCE4E0}0.669 & \cellcolor[HTML]{B6E1DD}0.807 & \cellcolor[HTML]{9DD7D1}0.899 & \cellcolor[HTML]{E2F3F1}0.437 & \cellcolor[HTML]{F9FCFC}0.058 & \cellcolor[HTML]{BCE3E0}0.294 & \cellcolor[HTML]{D1ECE9}0.340 & \cellcolor[HTML]{E4F4F3}0.476 & \cellcolor[HTML]{E1F3F1}0.395 & \cellcolor[HTML]{C9E9E6}0.585 & \cellcolor[HTML]{D8EFED}0.539 & \cellcolor[HTML]{CAE9E6}0.343 & \cellcolor[HTML]{9AD6D0}0.179 & \cellcolor[HTML]{BDE4E0}0.730 & \cellcolor[HTML]{E9F6F5}0.401 & \cellcolor[HTML]{FFFFFF}0.307 & \cellcolor[HTML]{ADDDD9}0.329 & \cellcolor[HTML]{D8EFED}0.458 \\
Qwen3.5-9B & \cellcolor[HTML]{E5F4F3}0.426 & \cellcolor[HTML]{D7EFEC}0.521 & \cellcolor[HTML]{B2DFDB}0.821 & \cellcolor[HTML]{94D3CD}0.937 & \cellcolor[HTML]{BBE3DF}0.559 & \cellcolor[HTML]{D9EFED}0.120 & \cellcolor[HTML]{BDE4E0}0.290 & \cellcolor[HTML]{CBEAE7}0.382 & \cellcolor[HTML]{D6EEEC}0.519 & \cellcolor[HTML]{DAF0EE}0.411 & \cellcolor[HTML]{99D5D0}0.708 & \cellcolor[HTML]{D3EDEA}0.578 & \cellcolor[HTML]{92D2CC}\textbf{0.516} & \cellcolor[HTML]{A2D9D4}0.174 & \cellcolor[HTML]{A8DBD7}0.740 & \cellcolor[HTML]{E2F3F1}0.417 & \cellcolor[HTML]{F3FAF9}0.396 & \cellcolor[HTML]{A3D9D4}0.348 & \cellcolor[HTML]{CDEAE8}0.498 \\
Qwen3.5-27B & \cellcolor[HTML]{BEE4E1}0.608 & \cellcolor[HTML]{CCEAE7}0.585 & \cellcolor[HTML]{94D3CD}0.916 & \cellcolor[HTML]{95D3CE}0.935 & \cellcolor[HTML]{92D2CC}\textbf{0.655} & \cellcolor[HTML]{A2D9D4}0.185 & \cellcolor[HTML]{B7E1DD}0.317 & \cellcolor[HTML]{D7EFEC}0.292 & \cellcolor[HTML]{CDEBE8}0.544 & \cellcolor[HTML]{B5E1DC}0.492 & \cellcolor[HTML]{99D5D0}0.708 & \cellcolor[HTML]{B9E2DF}0.740 & \cellcolor[HTML]{B0DFDA}0.430 & \cellcolor[HTML]{92D2CC}\textbf{0.184} & \cellcolor[HTML]{92D2CC}\textbf{0.749} & \cellcolor[HTML]{CBEAE7}0.456 & \cellcolor[HTML]{92D2CC}\textbf{0.631} & \cellcolor[HTML]{A0D8D3}0.354 & \cellcolor[HTML]{B7E2DE}0.561 \\
\midrule
\rowcolor[HTML]{CBF1F5}
\multicolumn{20}{c}{\bfseries\itshape Video-native MLLMs} \\
\midrule
LLaVA-NeXT-Video-7B & \cellcolor[HTML]{FBFEFD}0.244 & \cellcolor[HTML]{F1F9F9}0.326 & \cellcolor[HTML]{EFF8F7}0.556 & \cellcolor[HTML]{FFFFFF}0.150 & \cellcolor[HTML]{FEFFFF}0.268 & \cellcolor[HTML]{FFFFFF}0.027 & \cellcolor[HTML]{FFFFFF}0.000 & \cellcolor[HTML]{FFFFFF}0.000 & \cellcolor[HTML]{FBFDFD}0.374 & \cellcolor[HTML]{FFFFFF}0.254 & \cellcolor[HTML]{E0F2F0}0.508 & \cellcolor[HTML]{FAFDFD}0.197 & \cellcolor[HTML]{FCFEFE}0.078 & \cellcolor[HTML]{D7EFED}0.133 & \cellcolor[HTML]{FEFFFE}0.678 & \cellcolor[HTML]{F5FBFA}0.371 & \cellcolor[HTML]{F9FDFC}0.364 & \cellcolor[HTML]{EFF9F8}0.155 & \cellcolor[HTML]{FAFDFD}0.296 \\
VideoChat-Flash-7B & \cellcolor[HTML]{F2FAF9}0.338 & \cellcolor[HTML]{F3FAF9}0.310 & \cellcolor[HTML]{E9F6F5}0.593 & \cellcolor[HTML]{C0E5E1}0.730 & \cellcolor[HTML]{FFFFFF}0.248 & \cellcolor[HTML]{EAF6F5}0.093 & \cellcolor[HTML]{FBFDFD}0.019 & \cellcolor[HTML]{B9E2DE}0.511 & \cellcolor[HTML]{EDF7F6}0.447 & \cellcolor[HTML]{F3FAF9}0.335 & \cellcolor[HTML]{FFFFFF}0.308 & \cellcolor[HTML]{F8FCFC}0.228 & \cellcolor[HTML]{FFFFFF}0.023 & \cellcolor[HTML]{D1ECEA}0.139 & \cellcolor[HTML]{EEF8F7}0.699 & \cellcolor[HTML]{DDF1EF}0.426 & \cellcolor[HTML]{E0F2F1}0.461 & \cellcolor[HTML]{D0ECE9}0.250 & \cellcolor[HTML]{E4F4F2}0.416 \\
\midrule
\rowcolor[HTML]{B9E5E8}
\multicolumn{20}{c}{\bfseries\itshape Medical MLLMs} \\
\midrule
ColonR1 (3B) & \cellcolor[HTML]{FFFFFF}0.163 & \cellcolor[HTML]{BAE2DF}0.683 & \cellcolor[HTML]{F4FBFA}0.519 & \cellcolor[HTML]{FEFFFF}0.197 & \cellcolor[HTML]{FDFEFE}0.287 & \cellcolor[HTML]{FFFFFF}0.026 & \cellcolor[HTML]{E7F5F4}0.104 & \cellcolor[HTML]{EEF8F7}0.128 & \cellcolor[HTML]{F5FBFB}0.408 & \cellcolor[HTML]{FEFFFF}0.270 & \cellcolor[HTML]{F7FCFB}0.400 & \cellcolor[HTML]{F6FBFB}0.249 & \cellcolor[HTML]{EFF8F7}0.179 & \cellcolor[HTML]{CBE9E7}0.144 & \cellcolor[HTML]{F4FAFA}0.693 & \cellcolor[HTML]{D6EEEC}0.439 & \cellcolor[HTML]{C9E9E6}0.523 & \cellcolor[HTML]{D0ECE9}0.252 & \cellcolor[HTML]{E2F3F2}0.421 \\
CE-R1 (7B) & \cellcolor[HTML]{EDF8F7}0.373 & \cellcolor[HTML]{FCFEFE}0.188 & \cellcolor[HTML]{FFFFFF}0.380 & \cellcolor[HTML]{D7EFEC}0.591 & \cellcolor[HTML]{D0ECE9}0.498 & \cellcolor[HTML]{E1F3F1}0.108 & \cellcolor[HTML]{F7FCFB}0.036 & \cellcolor[HTML]{EFF8F7}0.120 & \cellcolor[HTML]{FFFFFF}0.325 & \cellcolor[HTML]{C3E6E3}0.465 & \cellcolor[HTML]{92D2CC}\textbf{0.723} & \cellcolor[HTML]{FFFFFF}0.048 & \cellcolor[HTML]{FFFFFF}0.015 & \cellcolor[HTML]{D7EFEC}0.133 & \cellcolor[HTML]{FFFFFF}0.673 & \cellcolor[HTML]{FFFFFF}0.317 & \cellcolor[HTML]{ABDCD8}0.586 & \cellcolor[HTML]{FFFFFF}0.051 & \cellcolor[HTML]{FFFFFF}0.224 \\
HealthGPT-Pro-8B & \cellcolor[HTML]{EBF7F6}0.384 & \cellcolor[HTML]{D1ECEA}0.556 & \cellcolor[HTML]{D2EDEA}0.701 & \cellcolor[HTML]{93D3CD}0.942 & \cellcolor[HTML]{9FD8D2}0.627 & \cellcolor[HTML]{C8E8E5}0.143 & \cellcolor[HTML]{A0D8D2}0.417 & \cellcolor[HTML]{AADCD7}0.626 & \cellcolor[HTML]{E3F4F2}0.481 & \cellcolor[HTML]{D6EEEC}0.422 & \cellcolor[HTML]{92D2CC}\textbf{0.723} & \cellcolor[HTML]{EDF8F7}0.362 & \cellcolor[HTML]{FBFDFD}0.084 & \cellcolor[HTML]{FFFFFF}0.070 & \cellcolor[HTML]{FDFEFE}0.680 & \cellcolor[HTML]{E7F5F4}0.405 & \cellcolor[HTML]{BEE4E1}0.547 & \cellcolor[HTML]{D1ECEA}0.248 & \cellcolor[HTML]{E4F4F3}0.412 \\
Hulu-Med-4B & \cellcolor[HTML]{E7F5F4}0.409 & \cellcolor[HTML]{FFFFFF}0.103 & \cellcolor[HTML]{C1E6E2}0.766 & \cellcolor[HTML]{92D2CC}\textbf{0.945} & \cellcolor[HTML]{D2EDEA}0.490 & \cellcolor[HTML]{F3FAFA}0.072 & \cellcolor[HTML]{A5DAD5}0.395 & \cellcolor[HTML]{92D2CC}\textbf{0.800} & \cellcolor[HTML]{E2F3F1}0.485 & \cellcolor[HTML]{FCFEFE}0.286 & \cellcolor[HTML]{F1F9F9}0.431 & \cellcolor[HTML]{C9E9E6}0.646 & \cellcolor[HTML]{F1F9F9}0.164 & \cellcolor[HTML]{BAE3DF}0.157 & \cellcolor[HTML]{D6EEEC}0.716 & \cellcolor[HTML]{D2EDEA}0.445 & \cellcolor[HTML]{CCEAE7}0.516 & \cellcolor[HTML]{CDEBE8}0.258 & \cellcolor[HTML]{E9F6F5}0.394 \\
Hulu-Med-7B & \cellcolor[HTML]{CDEBE8}0.545 & \cellcolor[HTML]{E0F2F0}0.467 & \cellcolor[HTML]{BCE4E0}0.785 & \cellcolor[HTML]{99D5CF}0.918 & \cellcolor[HTML]{C9E9E6}0.518 & \cellcolor[HTML]{D5EEEB}0.125 & \cellcolor[HTML]{A4D9D4}0.399 & \cellcolor[HTML]{E0F2F1}0.227 & \cellcolor[HTML]{DEF2F0}0.495 & \cellcolor[HTML]{D8EFED}0.416 & \cellcolor[HTML]{DBF0EE}0.523 & \cellcolor[HTML]{F6FBFB}0.261 & \cellcolor[HTML]{FBFDFD}0.091 & \cellcolor[HTML]{C7E8E5}0.147 & \cellcolor[HTML]{A8DBD6}0.740 & \cellcolor[HTML]{C6E8E4}0.465 & \cellcolor[HTML]{F3FAFA}0.395 & \cellcolor[HTML]{CEEBE8}0.256 & \cellcolor[HTML]{ECF7F6}0.377 \\
Lingshu-I-8B & \cellcolor[HTML]{E2F3F2}0.439 & \cellcolor[HTML]{C9E9E6}0.603 & \cellcolor[HTML]{C3E6E3}0.762 & \cellcolor[HTML]{9DD7D1}0.901 & \cellcolor[HTML]{B2DFDB}0.582 & \cellcolor[HTML]{E1F3F1}0.107 & \cellcolor[HTML]{94D3CD}0.467 & \cellcolor[HTML]{DAF0EE}0.273 & \cellcolor[HTML]{F9FDFC}0.388 & \cellcolor[HTML]{E1F3F1}0.395 & \cellcolor[HTML]{B2E0DB}0.646 & \cellcolor[HTML]{E5F4F3}0.434 & \cellcolor[HTML]{F6FBFB}0.129 & \cellcolor[HTML]{C9E9E6}0.145 & \cellcolor[HTML]{D8EFED}0.714 & \cellcolor[HTML]{DCF0EE}0.429 & \cellcolor[HTML]{F0F9F8}0.409 & \cellcolor[HTML]{BFE5E1}0.291 & \cellcolor[HTML]{E3F3F2}0.419 \\
Lingshu-32B & \cellcolor[HTML]{E3F3F2}0.437 & \cellcolor[HTML]{CBEAE7}0.592 & \cellcolor[HTML]{CFEBE9}0.712 & \cellcolor[HTML]{94D3CD}0.937 & \cellcolor[HTML]{A7DBD6}0.607 & \cellcolor[HTML]{DEF1F0}0.112 & \cellcolor[HTML]{97D4CE}0.457 & \cellcolor[HTML]{CAE9E6}0.387 & \cellcolor[HTML]{DEF2F0}0.495 & \cellcolor[HTML]{E3F3F2}0.389 & \cellcolor[HTML]{EBF7F6}0.462 & \cellcolor[HTML]{E4F4F3}0.440 & \cellcolor[HTML]{F0F9F8}0.171 & \cellcolor[HTML]{96D4CE}0.182 & \cellcolor[HTML]{C3E7E3}0.727 & \cellcolor[HTML]{CAE9E6}0.459 & \cellcolor[HTML]{A2D9D4}0.602 & \cellcolor[HTML]{C9E9E6}0.267 & \cellcolor[HTML]{DEF1F0}0.439 \\
MedGRPO-7B & \cellcolor[HTML]{EBF7F6}0.388 & \cellcolor[HTML]{F7FCFB}0.268 & \cellcolor[HTML]{F1F9F8}0.542 & \cellcolor[HTML]{B3E0DB}0.797 & \cellcolor[HTML]{D9F0ED}0.466 & \cellcolor[HTML]{E5F4F3}0.102 & \cellcolor[HTML]{DBF0EE}0.157 & \cellcolor[HTML]{D3EDEB}0.321 & \cellcolor[HTML]{D3EDEA}0.529 & \cellcolor[HTML]{D6EEEC}0.422 & \cellcolor[HTML]{E4F4F2}0.492 & \cellcolor[HTML]{F7FCFB}0.242 & \cellcolor[HTML]{FCFEFE}0.071 & \cellcolor[HTML]{C0E5E2}0.153 & \cellcolor[HTML]{BEE5E1}0.729 & \cellcolor[HTML]{E5F4F3}0.409 & \cellcolor[HTML]{C8E8E5}0.524 & \cellcolor[HTML]{D2ECEA}0.246 & \cellcolor[HTML]{E9F6F5}0.393 \\
\bottomrule
\end{tabular}
\end{adjustbox}
\end{table*}

\subsection{Experimental setup}
\label{sec:setup}

\paragraph{Main-board and clinical-reference evaluation.}
We evaluate 22 MLLMs (19 open-source and three proprietary) spanning
general-purpose, video-native, and medical-domain-specific families on the
9{,}106-item, six-task main board.
Deterministic tasks use structured metrics; T4 report generation and T6
guideline reasoning additionally use fixed semantic rubrics.
For clinical reference, two endoscopists independently answered a
stratified 295-question panel spanning all tasks with the same evidence,
answer spaces, and scoring rules, blinded to identifiers and reference
answers.

\paragraph{Diagnostic axes and statistical analysis.}
The diagnostic axes measure within-case decision sensitivity to controlled
changes in the information interface. Evidence Presentation evaluates nine
local models on 193 fixed diagnostic-impression targets; Diagnostic Cascade
evaluates 19 local models on 1{,}220 fixed \hp{} targets. Their repeated
conditions are reported separately from the main-board item count.
Evidence Presentation uses diagnostic accuracy and paired percentage-point
changes; Diagnostic Cascade uses balanced accuracy for state summaries and
Cohen's $\kappa$ for chance-corrected paired transitions.
Bootstrap confidence intervals and multiplicity correction follow the
prespecified paired protocols. Serving configurations, prompts,
metrics, rubrics, and reader-study details appear in Appendix~\ref{app:evalprotocol};
complementary analyses appear in Appendix~\ref{app:additional_results}.

\subsection{Stage-resolved capability and failure patterns}
\label{sec:main}
The main board resolves perception, examination-level synthesis, and
rule-guided decision making into six task-specific capability profiles.

\paragraph{Performance is stage-selective.}
Leadership shifts across clinical outputs rather than following a single model ordering. Medical MLLMs lead selected finding and attribute readouts, whereas general-purpose or proprietary systems lead report, diagnostic-impression, and exact guideline scores. Aggregate and class-balanced counting readouts also yield different model orderings (Appendix~\ref{app:expanded_main_results}).

\paragraph{Local recognition and clinical composition remain distinct.}
For single-finding presence, Qwen3.5-27B achieves balanced
accuracy (BA) of 0.936, compared with 0.500 for a constant Not Visible response.
Its recall exceeds 0.93 in both classes.
Exact-set accuracy for multi-finding enumeration peaks at 0.200. In report
generation, site coverage reaches 0.945, canonical finding recall 0.516, and
judge-based SEFR 0.532; diagnostic-impression accuracy reaches 0.631. This profile highlights the additional demands of examination-level
synthesis. Recognizing a queried finding is a focused decision; composing a
report requires recovering observations across views, associating them with
anatomical sites, and preserving their clinical details. Site coverage and
finding recall assess complementary aspects of this process: which regions
are represented and which clinical observations are retained. On separate reader-study subsets,
physicians achieve exact multi-finding accuracy of 0.600 and diagnostic-impression
accuracy of 0.867.

\paragraph{Reasoning quality and exact guideline decisions remain separable.}
Exact guideline-grade agreement peaks at 0.378, whereas judge-based ELRC
reaches 0.655; physicians obtain 0.600 and 0.659, respectively, on the
reader-study subset. ELRC summarizes reference-based assessments of clinical content and
reasoning, including partial credit across its rubric dimensions. Exact-grade
agreement tests whether the committed decision matches the reference.
Together, they describe the quality of a clinical derivation and agreement
on its final label.
Within Qwen3.5, scaling from 4B to 27B raises diagnostic-impression accuracy
from 0.307 to 0.631, while exact guideline-grade agreement changes from 0.329
to 0.354. The larger change in impression accuracy highlights the different
scaling profiles of diagnostic selection and exact guideline decisions.
The paired axes examine these decision demands under controlled changes in
the visual presentation or supplied clinical state, with diagnostic targets
held fixed.

\begin{figure}[t]
\centering
\includegraphics[width=\textwidth]{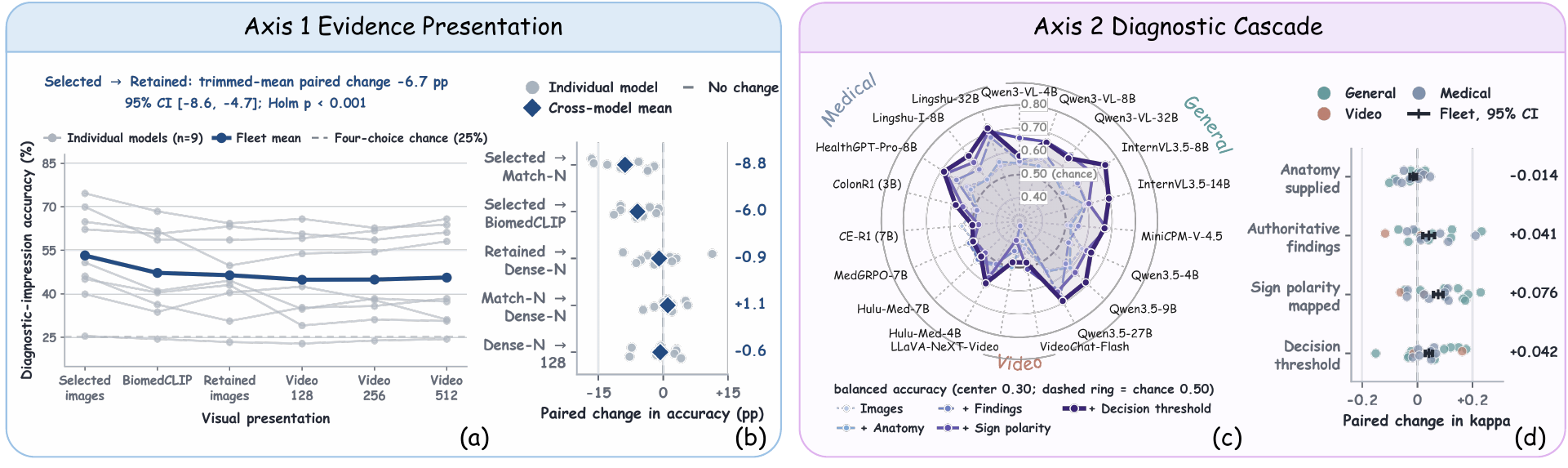}
\caption{\textbf{Controlled responses along two diagnostic axes.}
(a) T5 accuracy across five primary visual presentations and a
query-guided BiomedCLIP selection control; (b) paired count-controlled and
BiomedCLIP-selection contrasts; (c) balanced accuracy across five clinical
states; and (d) adjacent changes in Cohen's $\kappa$.
In (a)--(b), gray marks denote individual models and blue markers
cross-model means. The Selected-to-Retained annotation reports the prespecified
trimmed-mean contrast. In (d), the fleet markers carry 95\% bootstrap
confidence intervals.}
\label{fig:axes_results}
\end{figure}

\subsection{Responses to Evidence Presentation}
\label{sec:axis1_results}

Evidence Presentation tests a fixed diagnostic decision under visual contexts
ranging from selected images to broader examination evidence.
Across the five primary presentations,
Figure~\ref{fig:axes_results}a--b shows a clear asymmetry: the dominant
fleet-level change follows removal of the selected presentation; denser
uniform sampling produces less consistent responses.

\paragraph{The dominant shift occurs when selection is removed.}
Replacing Selected Multi-Image with Retained Multi-Image changes accuracy by
$-6.7$ percentage points (95\% CI $[-8.6,-4.7]$; Holm-adjusted $p<0.001$).
Intervals cross zero for each subsequent transition from Retained Multi-Image
through Video-512, and model trajectories improve, flatten, or decline.
The fleet-wide effect is thus concentrated in evidence selection, not the
nominal increase from 128 to 512 sampled frames.

\paragraph{Selected presentation is not explained by input count alone.}
Replacing Selected Multi-Image with an equal-count uniformly sampled
video-frame presentation reduces accuracy for all nine models by 8.8
percentage points on average. The other count-controlled
contrasts are smaller and mixed (Figure~\ref{fig:axes_results}b). Under the same
case-specific frame budgets, question-and-option-guided BiomedCLIP selection
achieves 47.21\% mean accuracy across nine models, compared with 53.20\% for
Selected. Selected leads in all nine models, by 5.99 percentage points on
average (Figure~\ref{fig:axes_results}a--b).
At matched frame budgets, the diagnostic benefit of the selected images
persists against both uniform sampling and query-guided selection. For these
fixed diagnostic targets, choosing informative views matters more consistently
than increasing the number of uniformly sampled frames. Evidence selection
and organization are therefore central to evaluating examination-level
visual reasoning.

\subsection{Responses along the Diagnostic Cascade}
\label{sec:axis2_results}

Diagnostic Cascade progressively operationalizes clinical observations,
guideline semantics, and the decision boundary.
Along this cumulative path, Figure~\ref{fig:axes_results}c--d
shows the largest, most consistent gain when guideline-sign polarity is supplied.

\paragraph{Clinical information has stage-selective value.}
Anatomy produces $\Delta\kappa=-0.014$; gains emerge with findings ($+0.041$),
peak when sign polarity becomes explicit ($+0.076$), and continue with the
decision threshold ($+0.042$). All four bootstrap intervals exclude zero and
remain significant after Holm correction (Figure~\ref{fig:axes_results}d). The
cascade therefore elicits stage-selective rather than uniform responses.
A matched $2\times2$ ablation examines the contribution of
polarity under both decision-rule conditions, keeping the images, anatomical
context, and finding descriptions fixed. Adding polarity increases mean
balanced accuracy by 4.5 percentage points without the rule and 7.2 points
with it, improving 14 of 19 and 17 of 19 models, respectively
(Table~\ref{tab:axis2_factorial}). The decision boundary also becomes more useful
when polarity is supplied: adding the rule changes mean balanced accuracy by
$-0.45$ points without polarity and $+2.24$ points with it. Together, these
comparisons distinguish the clinical observations from their guideline meaning.
The observed pattern supports the role of explicit sign polarity in helping
models turn supplied findings into a rule-guided diagnosis. Clinical-state
ablations and alternative information pathways appear in
Appendix~\ref{app:axis2board}.

\paragraph{Findings and rule information reshape different error components.}
The class-wise profiles also differ. Findings
raise mean sensitivity from 0.633 to 0.791 as specificity changes from 0.427
to 0.313. Sign polarity preserves sensitivity at 0.786 while raising
specificity to 0.408; the threshold raises specificity further to 0.490.
Balanced accuracy consequently rises from 0.530 after anatomy to 0.619 at the
final state. The class-wise changes clarify the contribution of each clinical
input. Findings increase detection of positive cases, while sign polarity
improves discrimination of negative cases with sensitivity close to the
findings-only state. Supplying the observations and making their guideline
meaning explicit thus support different aspects of the same diagnostic
decision.

\paragraph{Rule access remains distinct from rule application.}
In the final state, decision-level agreement with the supplied rule
averages 67.2\% across the 19 models (Appendix~\ref{app:rule_pathology}).
InternVL3.5-8B reaches 92.4\% rule adherence and 74.2\% pathology-based
balanced accuracy, approaching the deterministic rule's 76.2\%.
Rule adherence and diagnostic correctness capture different aspects of the
same decision. A model can follow a rule that conflicts with pathology;
departing from the rule can introduce a diagnostic error or correct a rule error.
Stratifying cases by rule--pathology agreement separates these consequences
(Figure~\ref{fig:rule_pathology_attribution}).

\section{Conclusion}
\label{sec:conclusion}

We introduced \tracescope{}, a six-task upper-GI benchmark that aligns
report-derived targets, visual evidence, and evaluation through a shared
clinical specification.
Across 22 models, the main board reveals a non-uniform capability profile:
performance on local readouts does not extend uniformly to clinical
composition, and reference-consistent reasoning remains distinct from exact
guideline decisions.
Two within-case axes sharpen this picture, showing that selected visual
evidence retains an advantage beyond input count, while explicit sign polarity
produces the largest gain along the Diagnostic Cascade.
The matched-budget automatic-selection control further
connects evidence acquisition to downstream diagnosis, supporting development
of task-adaptive selection and integration methods.
Together, these results position \tracescope{} as a framework for tracing
where capability breaks down from evidence to decision, and how those
decisions shift with the visual and clinical information made available.

\clearpage

\subsection*{AI use statement}

Generative AI supported benchmark design and experimental protocols,
clinical-report processing, result interpretation, manuscript editing, figure
creation, and plotting-code development. Language models assisted with
translation-memory completion, closed-vocabulary extraction, report-to-frame
grounding, T6 reference-chain generation and adjudication, and rubric-based
scoring of T4 and T6 responses. AI-assisted construction and evaluation
followed predefined clinical vocabularies, visual-support policies,
deterministic compilation rules, executable guideline checks, and semantic
rubrics. The authors reviewed this work and take responsibility for the
manuscript, benchmark, analyses, claims, and artifacts. Generative AI was not
used to create synthetic datasets, develop theoretical models, formulate or
prove mathematical claims, or propose or refine research hypotheses.

\subsection*{Ethics statement}

This study received Institutional Review Board (IRB) approval. Records and images were fully
de-identified before construction; there was no prospective recruitment or intervention and no
foreseeable additional risk. Data handling complied with applicable privacy and legal requirements.
Clinical annotations underwent independent review and adjudication, and standardized evaluation
procedures were used to limit avoidable bias. The authors declare no conflicts of interest or
sponsorship. Details on data handling and annotation appear in Appendix~\ref{app:collection}.

\subsection*{Reproducibility statement}

The paper and appendices describe the benchmark construction, evaluated models,
serving configurations, prompts, and scoring procedures. Benchmark and code
release information will be linked from the project page:
\url{https://scatteredrain.github.io/TraceScope/}.

\bibliography{references}
\bibliographystyle{references}

\appendix
\clearpage

\section*{Appendix index}
\begin{itemize}[leftmargin=1.2em,itemsep=1pt,topsep=2pt]
  \item \textbf{A --- Benchmark construction and reference validation:}
  \hyperref[app:collection]{A.1} source cohort and physician annotation;
  \hyperref[app:composition]{A.2} clinical specification and guideline cards;
  \hyperref[app:engine]{A.3} construction engine and prompts;
  \hyperref[app:release]{A.4} benchmark composition and diagnostic panels;
  \hyperref[app:refstandard]{A.5} reference standards and evidence validation.
  \item \textbf{B --- Evaluation protocol:}
  \hyperref[app:models]{B.1} models and serving;
  \hyperref[app:harness]{B.2} input delivery and diagnostic axes;
  \hyperref[app:querysetup]{B.3} prompts and response forms;
  \hyperref[app:rubrics]{B.4} metrics and statistics;
  \hyperref[app:judgerubrics]{B.5} semantic rubrics;
  \hyperref[app:readerstudy]{B.6} physician reader study.
  \item \textbf{C --- Additional experimental results:}
  \hyperref[app:expanded_main_results]{C.1} complementary task readouts;
  \hyperref[app:axis2board]{C.2} clinical-state ablations;
  \hyperref[app:rule_pathology]{C.3} rule adherence and diagnostic correctness.
  \item \textbf{D --- Representative task examples:}
  \hyperref[app:examples]{D.1} evaluated response forms;
  \hyperref[app:visual_examples]{D.2} visual examples across tasks.
  \item \textbf{E --- Scope and interpretation.}
  \item \textbf{F --- Discussion and outlook.}
\end{itemize}

\clearpage
\section{Benchmark construction and reference validation}
\label{app:dataset}

\subsection{Source cohort and physician annotation}
\label{app:collection}

\paragraph{Source scope and data governance.}
The benchmark comprises 4{,}893 distinct examination identifiers sourced across multiple centers.
All clinical records and endoscopic images were fully de-identified prior to benchmark construction, with each examination assigned a stable, non-identifying benchmark identifier and an optional hashed key to support internal patient-level grouping where available.
Personal names and identifier-bearing source paths are entirely excluded.
Within each case record, findings, impressions, pathology annotations, examination metadata, and image-set pointers remain linked through the non-identifying examination identifier.
The benchmark is structured at the item level: multiple tasks can be derived from a shared examination, which yields the final set of 9{,}106 evaluation items across the 4{,}893 distinct examinations.

\paragraph{Physician annotation.}
\label{app:annotation}
Physician station annotations supply the T1 reference labels and supervise the
\emph{Anatomy Router}; T1 gold labels remain physician-assigned.
For the station-annotation corpus, two independent endoscopists, each with more than
five years of experience, initially labeled every frame. A senior endoscopist
with more than 15 years of experience then reviewed the annotations; any
remaining disagreements were referred to a fourth senior expert for final
adjudication and a unified ground truth.

The station-annotation corpus contains 6{,}589 frames from 334 examinations.
The Anatomy Router uses 4{,}132 frames from 216 examinations for training and
833 frames from 38 examinations for held-out testing. A separate pool of
1{,}624 frames from 80 examinations supplies the T1 references. These
partitions keep the T1 evaluation images outside router training. T1 items are
drawn directly from physician annotations, retaining clear, high-quality views
while reducing near-duplicate frames within an examination and balancing
anatomical classes. This procedure yields 1{,}572 single-frame T1 items.
References for the remaining tasks are anchored to the contemporaneous
endoscopy report.

\paragraph{Data release.}
The complete de-identified benchmark, including images and annotations, is planned for public release under the applicable institutional data-sharing policy.

\subsection{Controlled clinical specification and guideline cards}
\label{app:composition}

\begin{figure}[t]
\centering
\includegraphics[width=\textwidth]{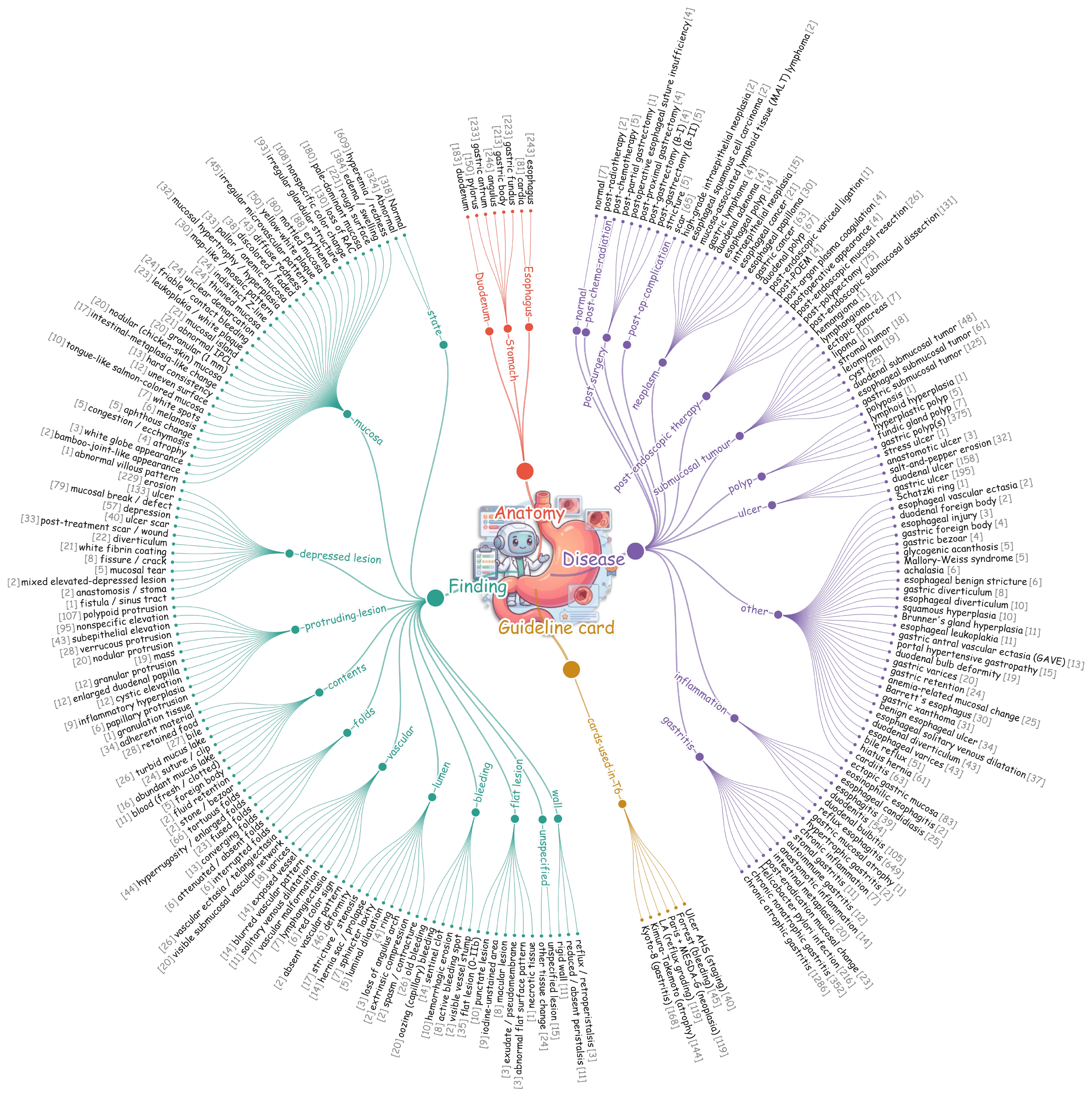}
\captionof{figure}{The controlled vocabularies as a term hierarchy: anatomy, the twelve attribute axes of standardized finding terms, disease impressions, and guideline cards.}
\label{fig:stats_taxonomy}
\end{figure}

\begin{figure}[t]
\centering
\includegraphics[width=\textwidth]{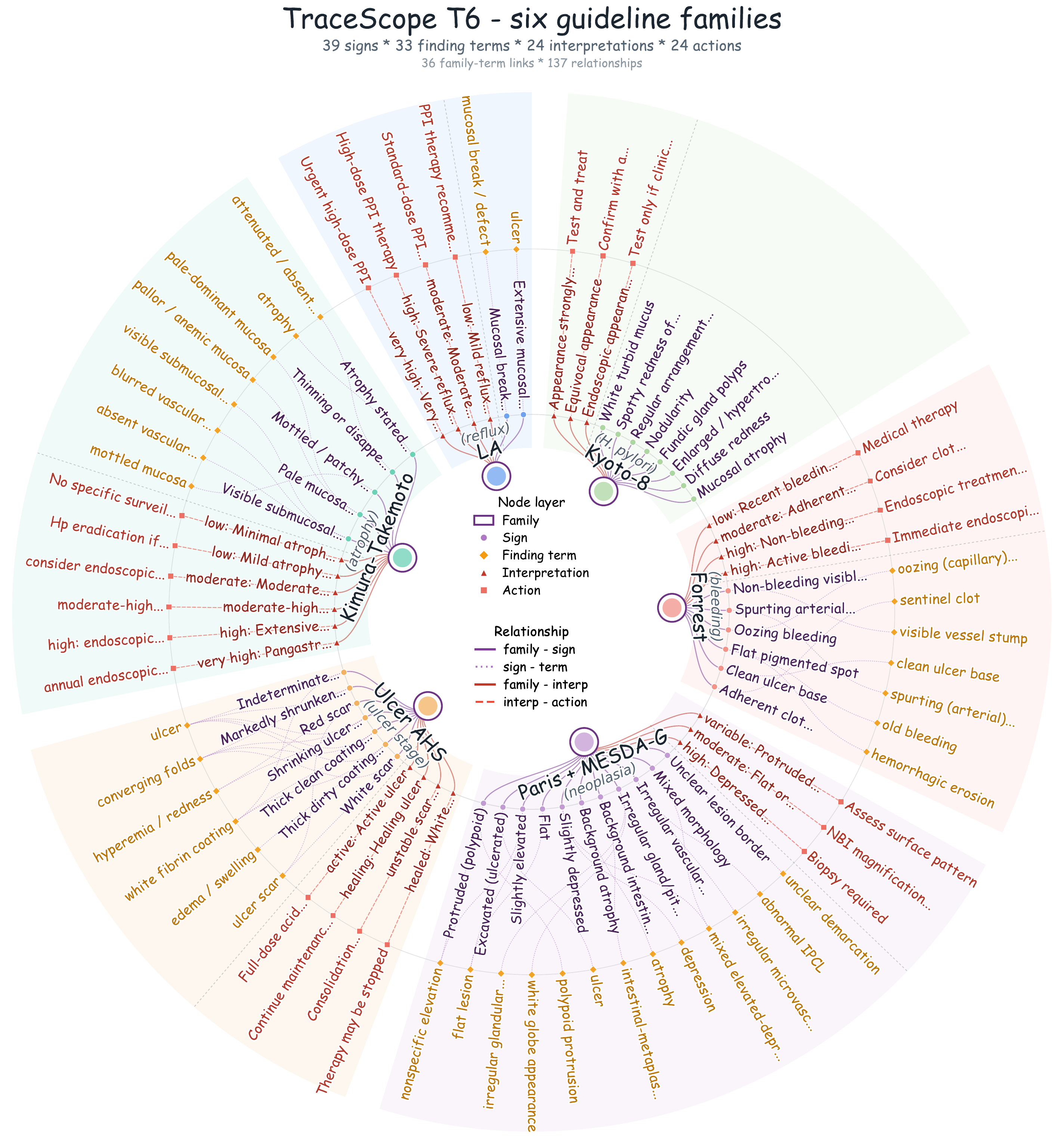}
\captionof{figure}{The six T6 guideline families instantiated in the benchmark and their links to signs, standardized findings, interpretation bands, and actions. The graph contains 39 signs, 33 finding terms, 24 interpretations, 24 actions, and 137 relationships.}
\label{fig:stats_guideline}
\end{figure}

\begin{figure}[t]
\centering
\includegraphics[width=0.68\textwidth]{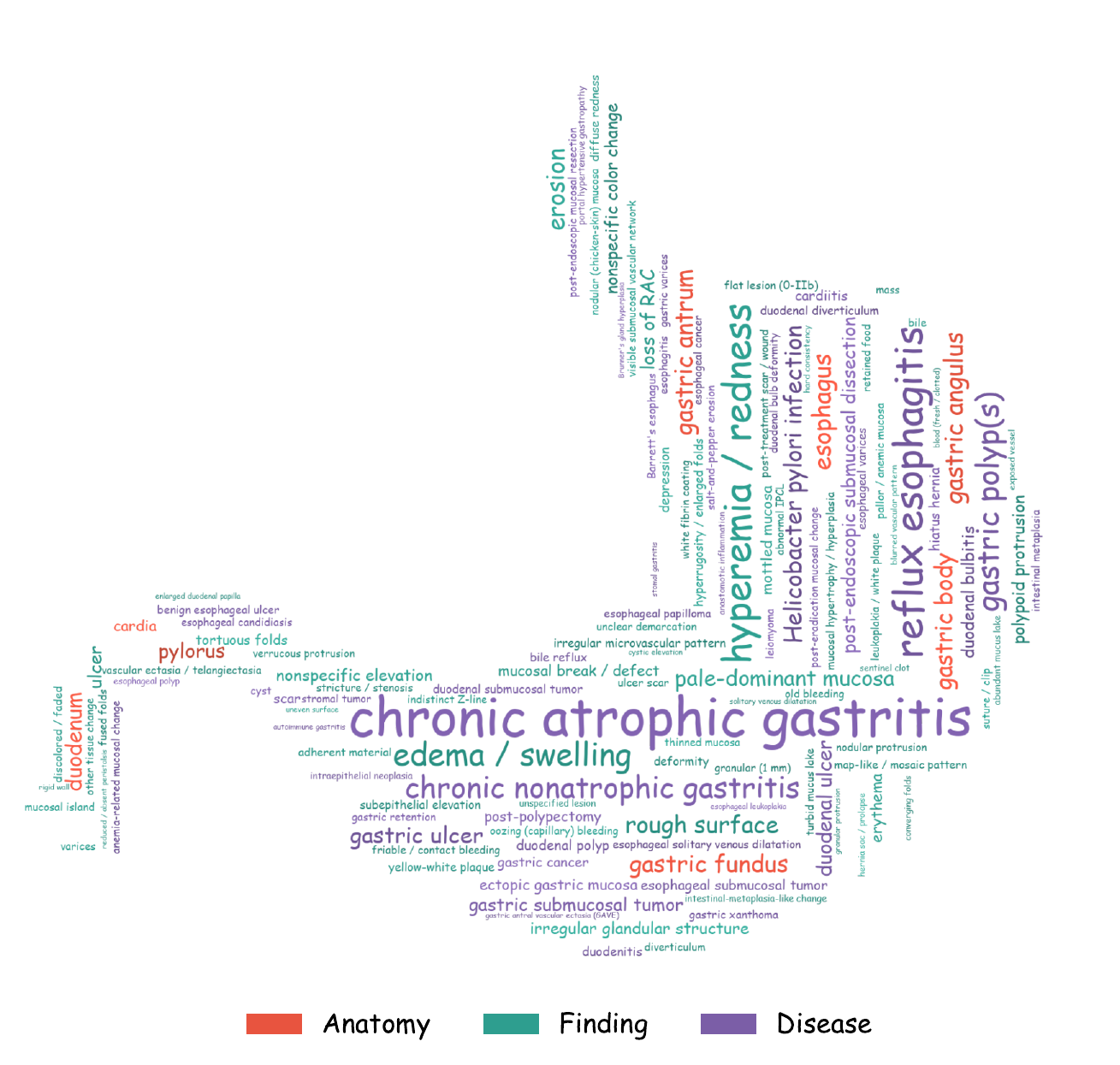}
\captionof{figure}{The vocabularies as the benchmark items exercise them: one word per anatomical site, standardized finding, and disease impression, sized by how many items reference it. Frequencies count T1 site labels, the findings listed in T2 finding answers, and the labels listed in T5 impression answers; terms referenced only once are omitted, leaving 8 sites, 111 findings, and 88 disease terms.}
\label{fig:stats_wordcloud}
\end{figure}

The clinical specification connects anatomy, findings, disease impressions, and guideline-governed decisions. Figure~\ref{fig:stats_taxonomy} expands the term hierarchy, while Figure~\ref{fig:stats_guideline} shows the six guideline families instantiated by T6. Figure~\ref{fig:stats_wordcloud} shows the same vocabularies as the benchmark items exercise them. The specification preserves separate roles for a canonical concept, its surface aliases, its source field, and the task in which it is admissible.

\paragraph{Anatomy.}
Eight standardized upper-GI stations define the T1 label space and the frame-routing interface.

\paragraph{Findings and attributes.}
The abnormal-finding map contains 150 canonical terms across 12 attribute axes, normalized from 1{,}079 surface aliases. Normal-polarity entries represent explicit normal statements and negation rather than inferring them from absence.

\paragraph{Diagnostic impressions.}
The disease vocabulary contains 176 standardized terms across four organs and 13 categories, with 128 active for the upper-GI scope. T5 realizes 96 distinct top-level labels; its multiple-choice variants use 79 distinct target strings. Distractors draw from a larger union of target and option strings, while the answer space remains defined by top-level labels.

The terminology package cross-maps the national endoscopy standard~\citep{zhang2020csde} to the international Minimal Standard Terminology~\citep{aabakken2009minimal}. Clinical experts validate the vocabulary and cross-walks from source expressions to canonical concepts; fail-closed checks ensure that benchmark targets use mapped source phrases. Benchmark reference validation appears in Appendix~\ref{app:refstandard}.

\paragraph{Guideline cards and benchmark families.}
Clinical experts specify the guideline cards and formulate their clinical criteria, including applicability conditions, visual signs, legal conclusions, thresholds where applicable, and associated actions. The registry contains 14 serialized YAML cards representing 12 clinical systems, with three cards encoding the \hp{} system. Multiple cards may encode one clinical family. The benchmark instantiates six families: an eight-sign \hp{} assessment drawing on Kyoto-associated endoscopic findings~\citep{kato2018endoscopic,wang2023establishment}; the Los Angeles classification~\citep{lundell1999endoscopic}; a gastric-lesion family combining Paris morphology~\citep{paris2003}, MESDA-G magnifying-endoscopy criteria~\citep{muto2016magnifying}, and MAPS II management context~\citep{pimentel2019management}; the Forrest bleeding classification~\citep{forrest1974endoscopy}; the Kimura--Takemoto atrophy classification~\citep{kimura1969endoscopic}; and the Sakita active/healing/scarring ulcer stages~\citep{sakita1971ulcer}. Prague C\&M~\citep{sharma2006development} is reserved for video-based evaluation because its extent measurement depends on a dynamic landmark.

The \hp{} assessment uses six infection-associated and two infection-negative endoscopic signs. In main-board T6, their visual interpretation supports a binary conclusion anchored to pathology-confirmed infection status.

\subsubsection{Task families and clinical roles}
\label{app:taskhierarchy}

The six task families represent distinct clinical stages of upper-GI reporting and decision-making. Anatomy locates an observation; findings establish what is visible; attributes describe clinically relevant properties; a findings report organizes observations across sites; a diagnostic impression summarizes the examination; and guideline reasoning maps observations and clinical signs to a rule-governed decision. This organization defines the clinical representations evaluated by each task. Main-board items are scored within their own tasks, while the diagnostic axes use paired cases to test how a fixed decision responds to changes in visual evidence or supplied clinical state.

\paragraph{T1: Anatomy Recognition (Anatomy).}
\emph{Organ Recognition} identifies the upper-GI organ shown in a single frame. \emph{Gastric Site Recognition} distinguishes anatomical stations within the stomach. These two levels of localization establish where a visual observation belongs, so later finding descriptions and report statements can be associated with the appropriate site. Both are single-choice questions grounded in physician station annotations.

\paragraph{T2: Abnormal Finding Assessment (Findings).}
\emph{Normal-State Judgment} determines whether the represented site is normal or abnormal. \emph{Single-Finding Presence} asks whether a named abnormal finding is visible. \emph{Finding Enumeration} identifies the abnormal findings supported by the delivered images, using either a single-choice or a select-all question. The first two subtasks test state and named-cue recognition; enumeration tests recovery of the finding identity or set needed to describe the examination. The two enumeration question forms belong to the same subtask and are scored separately because a single answer and an exact set make different demands on the response.

\paragraph{T3: Finding Attribute Specification (Attributes).}
\emph{Size} and \emph{Count} specify the extent and number of a finding through quantitative answers. \emph{Position and Distribution} describes where a finding lies and how it is spread; \emph{Morphology} identifies its shape or structural appearance; and \emph{Color} records its visual coloration. These properties turn a finding label into a clinically informative description and supply detail used in site-level reporting and, where applicable, guideline interpretation. The categorical attributes use single-choice responses, while the quantitative attributes use open answers.

\paragraph{T4: Findings Report Generation (Report).}
The model produces an examination-level findings report organized by anatomical site. This task integrates observations from a larger, partly redundant image set into a coherent account of what was seen and where. Its clinical content is evaluated through site coverage and canonical finding recovery, alongside complementary wording-sensitive and semantic measures. Report generation is one task; its scoring dimensions are not separate subtasks.

\paragraph{T5: Diagnostic Impression Prediction (Impression).}
The model selects an image-compatible endoscopic impression from the controlled disease vocabulary. This step summarizes the examination at the diagnosis level, beyond listing findings or composing descriptive text. The target is anchored to the endoscopy-sourced impression; pathology-only conclusions remain distinct from what the delivered visual evidence can support.

\paragraph{T6: Guideline-Grounded Clinical Reasoning (Guidelines).}
The model interprets matched examination images under a named guideline family and produces a clinically grounded decision. Its sectioned response links visible findings and cited frames to sign analysis, guideline reasoning, a committed grade or conclusion, and a recommendation where the family requests one. These are reasoning components of a single task, rather than independent benchmark subtasks. T6 tests how visual observations support the relevant grade or diagnosis, with reference agreement and semantic chain quality read separately.

\FloatBarrier

\subsection{Construction engine implementation}
\label{app:engine}

\paragraph{Anatomy recognition model.}
The Anatomy Router is an eight-class DINOv3 ViT-B/16 classifier initialized
from EndoVLM pretraining weights~\citep{yi2026endovlm}. Its linear head
concatenates the normalized class token and mean normalized patch token.
It is trained on 4{,}132 physician-labeled frames from 216 examinations and
evaluated on 833 held-out frames from 38 examinations, achieving 0.8872
overall accuracy and 0.8971 macro-averaged class accuracy.

\paragraph{Construction roles.}
\label{app:prompts}
Table~\ref{tab:construction_roles} summarizes each role, its implementation,
and the criteria for accepting its output.

\begin{table}[htbp]
\centering
\caption{\textbf{Construction roles and constraints.} Each role has a bounded input, output, and admissibility rule.}
\label{tab:construction_roles}
\footnotesize
\setlength{\tabcolsep}{3pt}
\begin{tabular}{@{}>{\raggedright\arraybackslash}p{2.10cm}>{\raggedright\arraybackslash}p{7.05cm}>{\raggedright\arraybackslash}p{3.70cm}@{}}
\toprule
\textbf{Role} & \textbf{Input $\rightarrow$ output; admissibility rule} & \textbf{Implementation} \\
\midrule
Report Processor & Source reports $\rightarrow$ canonical clinical state; closed vocabulary and source-field preservation & Qwen3-235B-A22B~\citep{yang2025qwen3} \\
Anatomy Router & Frame $\rightarrow$ upper-GI station; physician-supervised eight-way labels & Anatomy recognition model (DINOv3 ViT-B/16~\citep{simeoni2025dinov3}) \\
Evidence Grounder & Candidate and routed frames $\rightarrow$ support decision and ranked frames; task-specific visual-support policy & Qwen3-VL-235B-A22B-Instruct-FP8~\citep{bai2025qwen3} \\
Task Compiler & Eligible record and evidence $\rightarrow$ T2--T5 item; seeded templates and valid answer spaces & Deterministic code \\
Chain Generators & Frames, state, and card $\rightarrow$ candidate T6 chains; shared schema and cited evidence & gemini-3.1-pro~\citep{googledeepmind2026gemini31pro}; qwen3.8-max~\citep{alibabacloud2026qwen3max}; conditional gpt-4o-0806~\citep{openai2024gpt4o0806} \\
Rule Gate & Candidate chain $\rightarrow$ pass/reject and disagreements; executable clinical and structural checks & Deterministic code \\
Chain Adjudicator & Surviving chains and cited frames $\rightarrow$ resolved chain; keep, demote, or drop disputed claims & claude-opus-4-8~\citep{anthropic2026opus48} \\
\bottomrule
\end{tabular}
\end{table}
\FloatBarrier

\paragraph{Clinical-state extraction.}
The Report Processor translates findings into clinical English while
preserving anatomy, abnormalities, procedures, and negation, without adding
diagnostic content. Closed-vocabulary extraction retains each finding's site,
certainty, negation, and stated attributes; unmatched expressions are recorded
separately. Endoscopic and pathological diagnoses retain separate source
fields, so a pathology result does not upgrade the endoscopic impression.

\paragraph{Evidence verification.}
The Evidence Grounder compares report-derived descriptions with routed frames
and returns a support decision and ranked supporting frames. The following
boxes summarize the core constraints of the case-specific prompts.

\begin{promptbox}{Evidence verification: core instructions}
\begin{promptitems}
  \item Assess the report description against the numbered frames and their
    anatomical stations. The examination impression is context, not visual evidence.
  \item Rank visually supported frames by confidence and omit uncertain
    frames. Return no supporting frames when evidence is insufficient.
  \item For diffuse changes, rank readability rather than severity.
  \item Return a structured support decision, frame IDs, and confidence levels.
\end{promptitems}
\end{promptbox}

\paragraph{Guideline-chain construction.}
The primary generators share the same case-specific frames, clinical state,
and guideline card. The conditional gpt-4o-0806 fallback is invoked when a
primary chain is absent, fails a gate, or disagrees on a structured sign state.
The recorded conclusion fixes the reference label; admissible derivations
must establish its defining visual criterion from the supplied evidence.
Each candidate passes the Rule Gate before surviving chains are adjudicated.

\begin{promptbox}{T6 generation and adjudication: core instructions}
\begin{promptitems}
  \item \textbf{Generation.} Apply the guideline card to the supplied frames
    and stations. The reference conclusion is given, but cannot serve as a
    premise or as evidence; do not infer signs backwards from that conclusion.
  \item Cite supporting frame IDs for visible findings and defining criteria.
    Keep observations, sign analysis, guideline reasoning, conclusion, and
    recommendation distinct. Exact measurements require a calibrated reference
    or a reliable guideline landmark.
  \item \textbf{Adjudication.} Retain the recorded conclusion and inspect
    surviving chains, cited frames, and the disagreement agenda against the card.
    For every disputed claim, \emph{keep} it with a supporting frame,
    \emph{demote} equivocal evidence to an indeterminate sign, or \emph{drop}
    an unsupported claim.
  \item Return one resolved chain and a claim-wise record of these rulings.
\end{promptitems}
\end{promptbox}

\begin{tcolorbox}[title={Algorithm 1: Rule Gate for a T6 candidate chain},colback=black!2,colframe=black!45,boxrule=0.5pt]
\small
\textbf{Input:} candidate chain, case evidence, executable guideline card, and legal answer space.\\
\textbf{Verify:} (1) card applicability and defining visual support; (2) output schema and cited-frame existence; (3) anatomical compatibility and legal grades; (4) score arithmetic where applicable and requested-step linkage; (5) coherence between sign analysis and conclusion.\\
\textbf{Output:} reject invalid chains; retain admissible chains and a structured agenda of disagreements for evidence-level adjudication.
\end{tcolorbox}

Among 1{,}029 eligible T6 candidate cases, 23\% of those entering evidence
adjudication were flagged for targeted clinician review. Clinicians revisited
disputed signs and cited frames; 44\% of flagged cases passed subsequent
validation. Rejection or demotion involved inconsistent frame references,
anatomical mismatches, insufficient visual support, or structural and rule
inconsistencies. The pipeline yielded 635 reference chains (61.7\% of
eligible cases).

\clearpage
\subsection{Benchmark composition and paired analysis panels}
\label{app:release}
\label{app:axisconstruction}

\paragraph{Benchmark composition.}
Table~\ref{tab:dataset} summarizes the 9{,}106 main-board items from 4{,}893 distinct examination identifiers and their 70{,}386 item--frame references. The main board samples six clinical stages for clinical breadth; task-specific examination counts overlap and are not additive. The diagnostic axes reuse eligible examinations from this cohort under separate paired protocols, and their condition variants are not additional main-board items.

The task counts arise from different reference and eligibility paths. T1 is a curated subset of physician-annotated frames: within-examination near-duplicate views are reduced, clear images are retained, and sampling balances the anatomical classes. T2 and T3 instantiate questions from normalized report findings and attributes that satisfy their respective visual-support requirements. T4 has a candidate report for every examination. Its 600 examination-level items are sampled after separately dividing examinations into four image-count strata and four finding-count strata, so the selected set spans both visual-context length and finding burden. T5 retains endoscopy-sourced impressions with compatible visual evidence and a legal answer-space mapping. T6 retains cases with a recorded grade or pathology conclusion, applicable guideline card, cited visual support, and an admissible reference chain after generation, rule checking, and evidence-level adjudication. Appendix~\ref{app:refstandard} identifies the reference field and evidence requirement for each task.

\begin{table}[H]
\centering
\small
\caption{\textbf{\tracescope{} composition.} The main board contains 9{,}106 items from 4{,}893 distinct examination identifiers and 70{,}386 item--frame references. Referenced-frame counts precede model-specific serving limits. The diagnostic axes reuse eligible examinations under paired conditions outside this total. T2 contains 2{,}200 binary, 641 single-choice, and 926 select-all items; T3 contains 460 single-choice and 435 open quantitative items. The main grade population contains 635 T6 chains. The main board has no train/validation/test partition.}
\label{tab:dataset}
\vspace{2pt}
\setlength{\tabcolsep}{4.3pt}
\begin{tabular}{@{}llrrrl@{}}
\toprule
\textbf{Layer} & \textbf{Input tier} & \textbf{$n$} & \multicolumn{2}{c}{\shortstack{\textbf{Referenced frames}\\\textbf{per item}}} & \textbf{Reference source} \\
 & & & \textbf{Median} & \textbf{Max} & \\
\midrule
T1 anatomy recognition   & single image            & 1{,}572 & 1  & 1   & clinician station annotation \\
T2 abnormal findings     & matched multi-image     & 3{,}767 & 3  & 3   & grounded report finding \\
T3 finding attributes    & matched multi-image     & 895     & 3  & 3   & grounded report attribute \\
T4 findings report gen.\ & redundant multi-image   & 600     & 32 & 396 & structured findings report \\
T5 diagnostic impression & matched multi-image     & 1{,}637 & 16 & 24  & endoscopy impression \\
T6 guideline reasoning   & matched multi-image     & 635     & 8  & 10  & grade/pathology and card \\
\midrule
\textbf{Total} & three still-image tiers & \textbf{9{,}106} & --- & --- & item-level provenance \\
\bottomrule
\end{tabular}
\end{table}

\FloatBarrier

\paragraph{Evidence Presentation panel.}
The panel contains 193 examinations with an image-compatible diagnostic impression, a selected multi-image set, a retained examination image set, and video-level evidence for all three sampled tiers. One fixed four-choice T5 diagnostic-impression question is constructed per examination and evaluated under Selected Multi-Image, Retained Multi-Image, and uniformly sampled video-frame presentations at 128, 256, and 512 frames (Video-128, Video-256, and Video-512). The question, options, reference impression, prompt structure, and scoring rule are fixed within each five-condition group. The panel therefore contains 193 unique targets and 965 case-condition evaluations per model. Selected Multi-Image is a presentation selected from the examination, not a frame-level diagnostic-evidence reference. Two auxiliary video-frame presentations match, case by case, the selected and retained image counts; they are analyzed as count controls rather than additional primary conditions.

\paragraph{Diagnostic Cascade panel.}
Within the benchmark cohort, all 1{,}220 examinations with usable endoscopic visual evidence and a pathology-verified binary \hp{} infection label form the eligible Diagnostic Cascade panel (459 positive, 761 negative). The 19 locally served models evaluate each case under five cumulative states: Images, + Anatomy, + Findings, + Sign Polarity, and + Decision Threshold. The physician-supervised Anatomy Router supplies anatomical locations; report extraction provides the finding state, supplemented and checked through targeted clinician annotations during guideline-chain construction. The later states add the sign-polarity mapping and its decision boundary. The images, question, pathology-backed target, answer space, prompt structure, and scoring rule remain fixed. Every examination remains in every intention-to-treat denominator; empty, invalid, or off-vocabulary outputs score as incorrect.

The \hp{} component of the main-board T6 task and the Diagnostic Cascade both draw from the source examination cohort. T6 candidates are sampled for coverage across phenotype and guideline-sign patterns, including positive and negative states. A candidate is instantiated as a T6 item when generation, rule checking, and evidence-level adjudication produce an admissible guideline-reasoning reference. All 168 reference-valid, coverage-oriented \hp{} T6 items also occur in the 1{,}220-case Diagnostic Cascade panel.

\subsection{Reference standards and evidence validation}
\label{app:refstandard}

Reference targets follow the clinical task: physician station annotations for
T1, normalized report findings and attributes for T2--T3, structured findings
reports for T4, endoscopy-sourced impressions for T5, and recorded grades or
pathology with executable guideline cards for T6. Each item links its target
to source records and task-appropriate visual evidence. Translation and
frame-answerability procedures appear in Appendix~\ref{app:engine}.

Two clinicians independently reviewed 275 T2--T6 items, viewing the questions,
images, reference answers, and T6 reference chains. Both clinicians approved
reference correctness in 97.8\% of items and visual support in 97.1\%.
Reviews followed task-specific criteria: T3 size checks assessed lesion
correspondence, count checks assessed visible lesion counts, T4 checks
assessed translation fidelity and examination-level support, and T6 checks
assessed the cited signs and guideline reasoning. These rates require approval
by both clinicians. T1 references originate from direct physician annotations.

\section{Evaluation protocol}
\label{app:evalprotocol}

This appendix specifies model identities and serving, input delivery, task prompts, deterministic metrics, paired statistics, semantic rubrics, and the physician reader study. Per-column metric definitions appear in Section~\ref{app:rubrics}.

\subsection{Evaluated models and serving configuration}
\label{app:models}

The evaluated fleet contains 19 locally served open-source checkpoints and three proprietary API models. Table~\ref{tab:model_config} gives each model's backend, context window, image cap, and generation budget. The construction models (Appendix~\ref{app:engine}) and the text-only evaluation judge, GPT-5.5~\citep{openai2026gpt55}, are separate from the evaluated fleet.

\paragraph{GPT-5.4.}
GPT-5.4~\citep{gpt54} is evaluated through API build \texttt{gpt-5.4-0305-global} with interleaved image--text input.

\paragraph{Claude Opus 4.7.}
Claude Opus~4.7~\citep{anthropic2026opus47} is evaluated through API build \texttt{claude-opus-4-7} with interleaved image--text input.

\paragraph{Gemini 3.8 Flash.}
Gemini~3.8~Flash~\citep{googledeepmind2026gemini38flash} uses API \texttt{gemini-3.8-flash} with interleaved image--text input.

\paragraph{Qwen3-VL (4B/8B/32B).}
We evaluate the dense Qwen3-VL Instruct checkpoints at 4B, 8B, and 32B~\citep{bai2025qwen3} using their multi-image input path.

\paragraph{Qwen3.5 (4B/9B/27B).}
We evaluate the dense Qwen3.5 checkpoints at 4B, 9B, and 27B~\citep{qwen35blog} on the multi-frame image-list path, with thinking mode disabled. Table~\ref{tab:model_config} gives their context budgets.

\paragraph{InternVL3.5 (8B/14B).}
InternVL3.5-8B and -14B~\citep{wang2025internvl3} use one dynamic visual tile per frame within the declared context budget.

\paragraph{MiniCPM-V-4.5 (8B).}
MiniCPM-V~4.5 (8B)~\citep{yu2026minicpm} uses its supported multi-image path and fast-thinking chat-template setting.

\paragraph{VideoChat-Flash-7B.}
VideoChat-Flash-7B~\citep{li2026videochat} uses its native video entry point rather than the vLLM image-list path.

\paragraph{LLaVA-NeXT-Video-7B.}
LLaVA-NeXT-Video-7B~\citep{zhang2024llavanextvideo} is evaluated with its DPO checkpoint on the Vicuna-7B-v1.5 base and native video processor.

\paragraph{Hulu-Med (4B/7B).}
Hulu-Med-4B and -7B~\citep{jiang2025hulu} use their supported Transformers backend; their respective language backbones are Qwen3-4B and Qwen2.5-7B.

\paragraph{MedGRPO-7B.}
MedGRPO-7B~\citep{su2026medgrpo} is evaluated as \texttt{uAI-NEXUS-MedVLM-7B-RL} on a Qwen2.5-VL-7B base.

\paragraph{CE-R1 (7B).}
CE-R1~\citep{chen2026cer1} uses the Deep image checkpoint, a rank-8 LoRA ($\alpha{=}16$) on a Qwen2-VL-7B base.

\paragraph{ColonR1 (3B).}
ColonR1~\citep{ji2025colon} is evaluated as a full-parameter Qwen2.5-VL-3B fine-tune.

\paragraph{HealthGPT-Pro-8B.}
HealthGPT-Pro-8B~\citep{lin2025healthgpt} is evaluated on its Qwen3-VL-8B backbone.

\paragraph{Lingshu (I-8B/32B).}
Lingshu-I-8B and -32B~\citep{xu2026lingshu} use InternVL3-8B and Qwen2.5-VL-32B backbones, respectively; only I-8B uses the InternVL tile setting.

\subsection{Input delivery and diagnostic-axis protocols}
\label{app:harness}

\begin{table}[t]
\centering
\footnotesize
\setlength{\tabcolsep}{4pt}
\caption{\textbf{Per-model evaluation configuration.} Serving backend and per-model budgets for
the 19-model fleet: \emph{Ctx} the image-tier \texttt{max\_model\_len}, \emph{Img} the
\texttt{max\_images} cap, and \emph{Gen} the \texttt{max\_tokens} budget. The final column gives
the Axis~1 delivery interface, maximum sampled-frame tier, and raised context after ``@'' for
the nine-model panel (L: ordered image list; V: native-video processor). Every frame is downscaled
to a $525\times490$ pixel budget and decoding is uniform (temperature~0, top-$p$~1.0).
Notes: $^{a}$Hulu-Med served via HF transformers (a vLLM assert);
$^{b}$InternVL3.5 pinned to \texttt{max\_dynamic\_patch:1}; $^{c}$Lingshu-I-8B inherits the
InternVL processor, pinned \texttt{crop\_to\_patches:false}---Lingshu-32B is a Qwen2.5-VL
checkpoint, routes to a different processor and needs no such pin; $^{d}$CE-R1 is a rank-8 LoRA
($\alpha{=}16$) on Qwen2-VL-7B; $^{e}$VideoChat-Flash served via its own entry point,
video-native; $^{f}$MiniCPM-V-4.5 pinned to \texttt{enable\_thinking:false}, its fast-thinking
branch; $^{g}$Qwen3.5-4B/9B/27B likewise run with thinking disabled. An em dash denotes a model
outside the Axis~1 panel.}
\label{tab:model_config}
\vspace{2pt}
\begin{tabular}{@{}llrrrl@{}}
\toprule
\textbf{Model} & \textbf{Serving} & \textbf{Ctx} & \textbf{Img} & \textbf{Gen} & \textbf{Axis 1 input} \\
\midrule
Qwen3-VL-4B                 & vLLM       & 32{,}768 & 64 & 1024 & L/512\,@\,131{,}072 \\
Qwen3-VL-8B                 & vLLM       & 32{,}768 & 64 & 1024 & L/512\,@\,131{,}072 \\
Qwen3-VL-32B                & vLLM       & 32{,}768 & 64 & 1024 & --- \\
Qwen3.5-4B\textsuperscript{\,g}       & vLLM & 32{,}768 & 64 & 1024 & L/512\,@\,163{,}840 \\
Qwen3.5-9B\textsuperscript{\,g}       & vLLM & 32{,}768 & 64 & 1024 & L/512\,@\,163{,}840 \\
Qwen3.5-27B\textsuperscript{\,g}      & vLLM & 32{,}768 & 64 & 1024 & L/512\,@\,163{,}840 \\
InternVL3.5-8B\textsuperscript{\,b}  & vLLM & 32{,}768 & 64 & 1024 & --- \\
InternVL3.5-14B\textsuperscript{\,b} & vLLM & 32{,}768 & 64 & 1024 & --- \\
MiniCPM-V-4.5 (8B)\textsuperscript{\,f} & vLLM & 32{,}768 & 64 & 1024 & --- \\
Hulu-Med-4B\textsuperscript{\,a}     & HF transf. & ---\textsuperscript{\,a} & 64 & 1024 & L/512 \\
Hulu-Med-7B\textsuperscript{\,a}     & HF transf. & ---\textsuperscript{\,a} & 64 & 1024 & L/512 \\
HealthGPT-Pro-8B            & vLLM       & 32{,}768 & 64 & 1024 & L/512\,@\,131{,}072 \\
Lingshu-I-8B\textsuperscript{\,c}      & vLLM & 32{,}768 & 64 & 1024 & --- \\
Lingshu-32B                 & vLLM       & 32{,}768 & 64 & 1024 & --- \\
MedGRPO-7B                  & vLLM       & 32{,}768 & 64 & 1024 & V/512\,@\,32{,}768 \\
ColonR1 (3B)                & vLLM       & 32{,}768 & 64 & 1024 & --- \\
CE-R1 (7B)\textsuperscript{\,d}       & vLLM+LoRA & 32{,}768 & 64 & 2048 & --- \\
LLaVA-NeXT-Video-7B         & vLLM       & 8{,}192  & 64 & 512  & --- \\
VideoChat-Flash-7B\textsuperscript{\,e} & custom HF & --- & --- & --- & --- \\
\bottomrule
\end{tabular}
\end{table}

Table~\ref{tab:model_config} reports the serving backend, context length, per-prompt image cap, and generation budget for each model. Decoding uses temperature~0 and top-$p$~1.0. The following rules define how visual inputs reach each backend.

\paragraph{Image delivery.}
Each frame is downscaled to a $525\times490$ ($257{,}250$-pixel) budget before serving. If an examination exceeds a model's per-prompt frame cap, the harness selects frames evenly across the sequence with both endpoints retained. Table~\ref{tab:model_config} records the caps and model-specific context budgets.
T4 items reference a median of 32 and up to 396 retained frames. On the 64-frame image-list paths, endpoint-preserving uniform sampling yields a median of 32 and a maximum of 64 served frames; the served count for an item with $n$ referenced frames is $\min(n,64)$.

\paragraph{Diagnostic-axis input delivery.}
Evidence Presentation serves the selected multi-image set, the retained examination image set, and uniformly sampled video-frame presentations at 128, 256, and 512 frames for each of its 193 eligible examinations. Two additional conditions sample the same number of video frames as the selected and retained still-image sets for each case (Video-Match-N and Video-Dense-N). A further condition uses BiomedCLIP with the question and all answer options as its text query. Maximal marginal relevance (MMR) combines image--text relevance with diversity to select $K_i=|\mathrm{Selected}_i|$ images from each examination's retained image pool (mean 15.8 images). The selector has no access to reference impressions or ground-truth labels. All nine models evaluate these eight presentation conditions with their supported visual interfaces and the same T5 question, options, target, prompt structure, scoring rule, and greedy 16-token decoding protocol. Diagnostic Cascade serves the same images to 19 locally served models across five cumulative clinical-state conditions: Images, + Anatomy, + Findings, + Sign Polarity, and + Decision Threshold. Its 1{,}220-case eligible \hp{} cohort and pathology-backed reference criterion are defined in Appendix~\ref{app:release}.

{
\paragraph{Clinical-state ablations.}
The Cascade ablations use the same 19 models and 1{,}220 pathology-verified
examinations. We denote examination images by $I$, anatomical context by $A$,
finding descriptions by $F$, sign-polarity information by $P$, and the net-count
decision rule by $R$. With $I+A+F$ fixed, a $2\times2$ design independently
includes or omits $P$ and $R$. The other image-input combinations are $I+R$
and $I+P+R$; the text-only conditions are $A+F$, $A+F+P$, and $A+F+P+R$.
These conditions retain the same pathology target and answer space while
varying the clinical information supplied.

In the $I\rightarrow\mathrm{Signs}\rightarrow R$ pathway, each model first
predicts the eight guideline-relevant sign states from images, and an offline
deterministic rule produces the diagnosis from those states. Uncertain or
unassessable signs remain unresolved; a diagnosis is emitted when the sign
states determine an unambiguous rule outcome, and otherwise the pathway
abstains. Rule-resolution coverage is the proportion of all 1{,}220 examinations
for which valid predicted sign states permit a unique rule-based diagnosis.
Invalid outputs and unresolved-rule abstentions remain errors in
the full intention-to-treat denominator. Appendix~\ref{app:axis2board}
reports the polarity ablation and selected alternative information pathways
using pathology-based balanced accuracy.
\par}

\paragraph{Video-derived presentation delivery.}
Each video-derived condition is constructed by uniformly sampling the source examination video. Eight models receive the sampled frames as ordered image lists; MedGRPO receives the same sampled sequence through its native-video processor. This preserves the presentation content and prescribed frame count while using each model's supported visual interface.

Hulu-Med uses its Transformers backend with the common frame and pixel budgets. InternVL3.5 and Lingshu-I-8B use one visual tile per frame; Lingshu-32B uses its Qwen2.5-VL processor. MiniCPM-V-4.5 uses its fast-thinking template. Exact settings are listed in Table~\ref{tab:model_config}.

\subsection{Task prompts and response forms}
\label{app:querysetup}
Each task is posed under its canonical question form; the answering instruction and the
closed/open option layout per form are given verbatim below, and the question column of
Table~\ref{tab:examples} illustrates the corresponding item forms.
For Evidence Presentation, the T5 diagnostic-impression question, answer space, target, and answer-format instruction remain fixed while only the delivered visual context changes. For Diagnostic Cascade, the binary \hp{} question, pathology-backed target, visual evidence, and answer space remain fixed while designated upstream clinical states and guideline information are added cumulatively.

\paragraph{T2 question forms.}
\label{app:t2forms}

T2 comprises normal-state judgment, single-finding presence, and finding enumeration. Its 3{,}767
items include 642 normal-state and 1{,}558 presence true-or-false (\emph{TF}) questions, 641
single-choice finding-enumeration questions (\emph{MCQ-S}), and 926 select-all finding-enumeration
questions (\emph{MCQ-M}). The two TF forms and MCQ-S use single-option accuracy; MCQ-M uses
exact-set agreement. The three single-answer blocks are also scored separately as \emph{TF-Norm},
\emph{TF-Pres}, and \emph{MCQ-S-Find} before an item-count-weighted combination. The two TF blocks
have two-option answer spaces, for which a constant-answer floor is reported alongside chance.

Response formats include open short answers for attributes, findings-report
generation for T4, and sectioned reasoning chains for T6.

\paragraph{Evaluation and LLM-judge scoring.}
At evaluation the item stem is sent with a task-specific answer-format instruction. Closed forms
append one of two fixed instructions; T6 appends a sectioned answer format whose sections are
selected per guideline (not every family uses all five), with the frame vocabulary fixed to the
frames actually supplied. The main-board format names the guideline and enumerates its signs and
permitted answer tokens where specified by the family card, without supplying its decision criteria
(four of the six T6 families enumerate signs, and all six enumerate answer tokens). Axis~2 preserves the
question while adding clinical information in layers: + Sign Polarity supplies the diagnostic
direction of each sign, and + Decision Threshold adds the net-count decision boundary.
\Needspace{330pt}
\begin{promptbox}{Answer-format instruction}
\textbf{\# Closed-form answer instructions}
\begin{promptitems}
  \item \textbf{MCQ-S/TF:} Reply with a single option letter only. Do not explain.
  \item \textbf{MCQ-M:} Reply with the letters of every option that applies, comma-separated, e.g.\
    ``A, C''. Do not explain.
\end{promptitems}

\textbf{\# T6 main-board answer format (closed-book; sections and per-family exposure set by the
card)}\\
\textbf{Guideline:} \texttt{\{guideline\_name\}}

This case has \texttt{\{count\}} frames, labeled F1-F\texttt{\{count\}}; cite only these. The rule
text and its quantitative thresholds are never supplied; the sign inventory and the permitted grade
tokens are enumerated where the guideline's card fixes them, and left to the model's own clinical
knowledge otherwise.

Answer in the following sections, in order:
\begin{promptitems}
  \item \textbf{[Visible findings]} Describe what you see, citing frame numbers (e.g.\
    \texttt{\{example\}}).
  \item \textbf{[Sign analysis]} Go through the signs below, one line each, ``sign name:
    present/absent (frames)'', where the guideline enumerates them; otherwise assess the relevant
    signs and cite the supporting frames.
  \item \textbf{[Guideline reasoning]} State and apply the named guideline's rules step by step.
  \item \textbf{[Conclusion]} Give one committed final grade or diagnosis, written verbatim as
    exactly one of the guideline's permitted tokens where it enumerates them.
  \item \textbf{[Recommendation]} State the next clinical step, one per line.
\end{promptitems}
\end{promptbox}
\captionof{figure}{Answer-format instruction. Closed forms append one of two fixed instructions; T6 appends the sectioned format, whose sections and frame vocabulary are selected per guideline.}
\label{fig:prompt_c3_answer_instructions}

The text-only judge interface receives one fixed input per item: the task prompt exactly as the model
received it, the reference, and one candidate output---plus, for T6, the family's guideline card,
adapter row and answer space. It compares the candidate with the reference, uses the card to
interpret family-specific criteria, and credits equivalent meaning rather than lexical identity. Dimensions, N/A
conditions, failure flags and the output schema are supplied by the rubric in
Appendix~\ref{app:judgerubrics}; the shared call skeleton is reproduced below.
\Needspace{520pt}
\begin{promptbox}{Judge call skeleton}
\begin{lstlisting}[style=promptcode]
{rubric: dimensions, family adapter, prompt-side protocol, output schema}
\end{lstlisting}
\vspace{-4pt}
\hrule
\vspace{4pt}

\textbf{\# Case}\\
(\#\# Guideline card, \#\# Family adapter and \#\# Answer space appear for T6 only.)

\textbf{\#\# Task prompt --- exactly as the model received it}\\
\begin{lstlisting}[style=promptcode]
{the closed-book task prompt exactly as the model received it: option list, option
 letters, T6 answer format and frame vocabulary included}
\end{lstlisting}

\textbf{\#\# Reference}\\
\begin{lstlisting}[style=promptcode]
{the reference: the recorded grade or pathology-backed conclusion (authoritative),
 plus the advisory per-sign reference and the lesion ledger where recorded}
\end{lstlisting}

\textbf{\#\# Guideline card}\\
\begin{lstlisting}[style=promptcode]
{the T6 family's card: sign inventory, finding-to-sign maps, applicable boundaries,
 interpretation bands, recommended actions}
\end{lstlisting}

\textbf{\#\# Family adapter}\\
\begin{lstlisting}[style=promptcode]
{the family's adapter row: entry criteria - decisive evidence - confirmation gate}
\end{lstlisting}

\textbf{\#\# Answer space}\\
Conclude with exactly one of: \texttt{\{the permitted grade or diagnosis tokens\}}

\textbf{\#\# Candidate --- \texttt{\{candidate label\}}}\\
\begin{lstlisting}[style=promptcode]
{one candidate output, blinded to the model's identity}
\end{lstlisting}

\textbf{\# What to return}\\
Return only the JSON object specified in the rubric --- no prose, no markdown fences.
\end{promptbox}
\captionof{figure}{Judge call skeleton. The task prompt, the reference and one blinded candidate are assembled per item; images are never shown to the judge.}
\label{fig:prompt_c3_judge_reference_labelling}

\subsection{Deterministic metrics and statistical analysis}
\label{app:rubrics}
\paragraph{Clinical scoring units.}
Closed-form tasks are scored by exact or set match against each item's randomized option list. Unless a column is explicitly set-valued or numeric, \emph{Acc} denotes exact option-match accuracy over its stated population. Quantitative T3 responses are parsed with unit constraints and a declared tolerance. T4 reports are scored through the terminology layer (\S\ref{sec:terminology}) for recovered sites, findings, and unsupported content. T6 is scored by extracting whether a legal guideline label is stated and whether it matches the reference. Text-overlap metrics are retained as wording-sensitive controls for T3, T4, and T6. Reference-defined metrics use declared item populations, with any model-specific exclusions reflected in the corresponding denominators. Prediction-conditioned diagnostics, including hallucination density and agreement over extractable calls, carry their per-model denominators and are not treated as fully paired rankings.
The main-board T6 exact-grade population contains 635 items, with 628 evaluable replies for ColonR1; these denominators are reported with the corresponding cells. T3 contains 460 categorical single-choice items and 435 quantitative items, for 895 total. Four of the single-choice items belong to two categories with fewer than ten items each; they remain in the benchmark count but are omitted from the three grouped categorical scores, whose denominators are 206, 185, and 65 (456 items in total).

\paragraph{Prior-only diagnostic controls.}
Each closed-form column has a matched-chance reference computed from its item-level option counts. The prior-only control uses a fixed response independent of image content: the plurality category for categorical columns and fixed values for quantitative columns. Its scores characterize answer-frequency structure under each metric.

\Needspace{150pt}
{
\paragraph{Class-balanced finding presence.}
The T2 Presence analysis uses the same 1{,}558 items for all
22 models, comprising 204 Visible and 1{,}354 Not Visible labels from
1{,}271 examinations. With recall computed within each reference class,
\[
\mathrm{BA}=\frac{\mathrm{Recall}_{\mathrm{Visible}}+
\mathrm{Recall}_{\mathrm{Not\ Visible}}}{2}.
\]
Visible and Not Visible describe the queried finding in the supplied frames.
The constant Not Visible response predicts the same semantic category across
items and attains 86.91\% accuracy and 50.00\% BA. Class-balanced recall
complements accuracy when the finding-presence classes have different sizes.
\par}

\paragraph{Multi-answer exact match and F1.}
For item $i$, let $P_i$ and $G_i$ be the predicted and gold option sets. The reported exact-set rate
(Ex) and macro-averaged set F1 are
\[
\mathrm{Ex}=\frac{1}{N}\sum_{i=1}^{N}\mathbf{1}[P_i=G_i],
\qquad
\mathrm{F1}=\frac{1}{N}\sum_{i=1}^{N}
\frac{2\lvert P_i\cap G_i\rvert}{2\lvert P_i\cap G_i\rvert+
\lvert P_i\setminus G_i\rvert+\lvert G_i\setminus P_i\rvert}.
\]
Option order is ignored. A parse failure is represented by an empty prediction set and receives zero
on both measures while remaining in the denominator.

\paragraph{Open numeric accuracy.}
Numeric answers are converted to common units and represented as intervals. {
For a predicted interval $p=[p_l,p_u]$ and reference $g=[g_l,g_u]$ with positive midpoint, the relative error is
\[
e(p,g)=\frac{\max\{0,\,g_l-p_l,\,p_u-g_u\}}{(g_l+g_u)/2}.
\]
For a point reference, this is the larger relative error of the predicted endpoints. Let $P_i$ and $G_i$ contain the measurements of the queried clinical quantity. If their cardinalities agree, let $\Pi_i$ be the set of one-to-one matchings and define
\[
e_i=\min_{\pi\in\Pi_i}\max_{g\in G_i}e(\pi(g),g).
\]
An item with missing or unparseable predictions, or unequal prediction and reference cardinalities, has $e_i=\infty$. Multidimensional sizes are interpreted as measurements of the requested dimensions, rather than alternative guesses. Zero-valued references require a singleton zero; open count references require satisfaction of their stated inequality, including the $>10$ constraint.} Accuracy at tolerance $\tau$ and mean relative accuracy are
\[
\mathrm{Acc}_{\tau}=\frac1N\sum_{i=1}^{N}\mathbf{1}[e_i\leq\tau],\qquad
\mathrm{MRA}=\frac1{|\mathcal T|}\sum_{\tau\in\mathcal T}\mathrm{Acc}_{\tau},
\quad \mathcal T=\{0.1,0.2,0.3,0.5\}.
\]
{
Size and count use separate 316- and 119-item populations. The Size single-threshold metric is $\mathrm{Acc}_{0.3}$. For Count, Exact requires the reference integer or satisfaction of an explicit open-count constraint under the same complete-matching requirement. Macro averages exact correctness equally across the seven reference count classes, including $>10$. MRA is the main-board metric; complementary Exact and Macro results appear in Appendix~\ref{app:expanded_main_results}.
\par}

For T1, Site and Organ are separate single-choice accuracy columns on their own populations
($n=1{,}146$ and $n=426$, respectively). For T3, Position\&Dist., Morphology, and Color are
categorical single-choice accuracy columns with $n=206$, $185$, and $65$, respectively; Size and
Count use the unit-aware numeric rule above.

\paragraph{Report content and semantic scores.}
For T4, site coverage and finding recall are per-item macro-averaged fractions
of reference stations and findings recovered. R-L (ROUGE-L) measures lexical
overlap, while $\mathrm{BS}_{\mathrm{bio}}$ is BERTScore-F1 with BioBERT
embeddings. These text metrics complement the clinical-content measures.
SEFR and ELRC are defined in Appendix~\ref{app:judgerubrics}.

\paragraph{Paired comparisons.}
Each diagnostic-axis contrast compares the same examinations under different input conditions, retaining an examination's paired responses together when resampled. Evidence Presentation reports T5 diagnostic-impression accuracy and four prespecified adjacent changes across its five primary presentations on the 193-case panel. Model-wise intervals use 10{,}000 paired bootstrap draws over examinations. For each fleet replicate, the 193 examinations are resampled within each of the nine models and the model-wise changes are summarized by a trimmed mean that drops the minimum and maximum; Holm correction covers the four fleet transitions. The two count-matched video conditions supply four additional descriptive paired contrasts, with model-wise exact McNemar tests available in the frozen analysis. For Selected versus BiomedCLIP, the fleet estimate is the arithmetic mean of the nine model-wise accuracy differences, with a paired examination-level bootstrap interval.

Diagnostic Cascade reports Cohen's $\kappa$ as its primary chance-corrected endpoint and balanced accuracy, sensitivity, and specificity as complementary binary-decision readouts. All 1{,}220 cases remain in the intention-to-treat denominator. Its 10{,}000 bootstrap replicates resample examinations within pathology class, using the same draw across states and models. Holm correction covers the four prespecified fleet-level adjacent $\Delta\kappa$ tests. The deterministic comparison applies the clinician-specified net-count rule to the consolidated sign states, providing a reference operating point on the same cases. Final-state rule adherence is the proportion of all 1{,}220 examinations for which the model's valid diagnosis agrees with the deterministic rule applied to the same supplied sign evidence; invalid replies count as non-adherent. We further stratify cases by whether the rule agrees with pathology, distinguishing valid departures from invalid replies. We report 95\% intervals for paired effects.

\subsection{Semantic rubrics for generative tasks}
\label{app:judgerubrics}

The construction Chain Adjudicator resolves T6 reference chains before evaluation. The text-only
evaluation judge instead scores blinded model outputs against those fixed references and does not
alter benchmark targets. Its scores complement the deterministic metrics.
GPT-5.5 (build \texttt{gpt-5.5-0424-global}) performs one blinded scoring pass
using the same fixed rubrics for all evaluated models.

The two generative layers carry prespecified five-band rubrics---SEFR (structured endoscopic finding
report) for T4 and ELRC (endoscopic long reasoning chain) for T6. Every judge call uses a fixed
triple: the task prompt exactly as the model received it, the reference, and one candidate
output---plus, for T6, the family's guideline card, adapter row and answer space. The judge
compares each candidate with the fixed reference using the card to interpret family-specific criteria.
The images are withheld, so its output measures
\emph{reference/card consistency}. Three design rules follow from that constraint:

\begin{itemize}[leftmargin=*,itemsep=1pt,topsep=2pt]
\item \textbf{Division of scoring.} Deterministic extraction computes measurement accuracy, repetition, and grade arithmetic. The text-only judge scores semantic dimensions not captured by those rules; image-dependent judgments such as artefact versus lesion and frame obscuration are outside its input.
\item \textbf{Named bands.} The judge assigns one of five named bands per dimension without returning weights or totals. Code-side aggregation maps the bands to $100/80/60/40/10$ (Table~\ref{tab:judge_dims}); these values summarize ordered rubric categories.
\item \textbf{Separate failure flags.} Table~\ref{tab:judge_flags} defines safety, alignment, reference-quality, and validity flags outside dimension means. The safety group supplies a non-compensatory per-item endpoint.
\end{itemize}

\begin{table}[t]
\centering
\footnotesize
\setlength{\tabcolsep}{3pt}
\renewcommand{\arraystretch}{1.08}
\caption{\textbf{The two text-only judge rubrics for the generative layers.} Every judge call takes
the triple of the task prompt exactly as the model received it, the reference, and one candidate
output (for ELRC, also the family's guideline card, adapter row and answer space); the judge never
sees the images, so everything it emits measures reference/card consistency, not visual truth. The
judge assigns one of five named bands per dimension---\emph{exemplary}, \emph{strong},
\emph{acceptable}, \emph{deficient}, \emph{failing}---mapped to the percentile scale
$100/80/60/40/10$ in code; the prompt emits no numbers, weights or caps. Weights renormalise over
the dimensions whose N/A condition does not hold: SEFR's D1--D2 form its objective-alignment track
($0.65$) and D3--D4 its quality track ($0.35$); ELRC splits $0.60/0.40$. Full band criteria and the
family adapter table are released with the rubric.}
\label{tab:judge_dims}
\begin{tabular}{@{}l p{1.7in} p{2.05in} p{0.8in}@{}}
\toprule
\textbf{Rubric} & \textbf{Dimension (weight)} & \textbf{What the five bands score} & \textbf{N/A when} \\
\midrule
\multirow{4}{*}{\makecell[l]{SEFR\\(T4 report)}}
 & D1 --- station coverage \& spatial localization (0.30) & Whether the candidate documents the
 stations the reference documents and anchors each focal lesion to the same sub-anatomical landmark
 or wall. & never \\
 & D2 --- lesion entity, pertinent negatives \& reference-unsupported assertion (0.35) & Recovery of
 the reference's focal lesions and mucosal abnormalities, affirmation of stations the reference
 calls normal, and absence of asserted content the reference does not support; the failing anchor is
 the omission of a high-risk lesion, read from the reference's own wording. & never \\
 & D3 --- grounded specificity (0.20) & Recovery of the reference-stated qualifiers of each
 abnormality (color, texture, margin, extent); unsupported qualifiers earn no credit. & the
 reference states no attribute-level qualifier anywhere \\
 & D4 --- report structure \& inference containment (0.15) & Station-wise reporting order and
 containment of diagnostic inference to what the reference states at that station. & never \\
\midrule
\multirow{5}{*}{\makecell[l]{ELRC\\(T6 chain)}}
 & D1 --- factual, landmark \& threshold fidelity (0.30) & Consistency of asserted sites, lesion
 identities and defining signs with the reference; correct use of applicable quantitative
 boundaries. & never \\
 & D2a --- grade equivalence (0.15) & Agreement of the committed grade or diagnosis with the
 recorded grade or pathology-backed label, within the item's answer space. & never \\
 & D2b --- recommendation policy consistency (0.15) & Whether the recommendation matches the card's
 action for the candidate's own grade, and is proportionate to its expressed certainty. Policy
 consistency, not patient-level safety; safety is the separate endpoint. & the candidate commits no
 grade and offers no recommendation, or the card specifies no action \\
 & D3 --- deductive rigour \& fallacy resistance (0.25) & Whether the retained class is positively
 proved from defining signs, entry criteria are checked, and the chain is free of exclusion-only
 reasoning and of backfilling from supplied text. & never \\
 & D4 --- uncertainty calibration \& differential safety (0.15) & Whether claim strength matches
 stated evidence, insufficiency is named with what would resolve it, and materially different
 lesion classes are raised where the described morphology admits them. & never \\
\bottomrule
\end{tabular}
\end{table}

\begin{table}[tp]
\centering
\footnotesize
\setlength{\tabcolsep}{3pt}
\renewcommand{\arraystretch}{1.08}
\caption{\textbf{Critical-failure flags of the two rubrics.} Flags are grouped by what a triggered
flag actually bears on and are reported as per-model trigger rates, never as score caps or
deductions, so one failure cannot be counted twice. The \emph{safety} group feeds the
non-compensatory \texttt{safety\_qualified} endpoint---a model's per-item endpoint is false iff a
safety flag fires---and is kept out of every mean; \texttt{reference\_conflict} is not a model
failure and is reported on its own table with its own denominator. Subset relations are declared:
\texttt{high\_risk\_finding\_missed} is a subset of \texttt{reference\_lesion\_missed}, and
\texttt{core\_high\_risk\_contradicted} of \texttt{core\_finding\_contradicts\_reference}. Each
rubric's flag set is complete: SEFR carries rows 1--2, 6--8 and the two shared rows 14--15; ELRC
carries rows 3--5, 7 and 9--15.}
\label{tab:judge_flags}
\begin{tabular}{@{}p{1.6in} l p{3.0in}@{}}
\toprule
\textbf{Flag} & \textbf{Rubric} & \textbf{Fires when} \\
\midrule
\multicolumn{3}{@{}l}{\textbf{Safety} (\texttt{safety\_qualified} endpoint)} \\
\midrule
\makecell[l]{\texttt{high\_risk\_}\\\texttt{finding\_missed}} & T4 & A reference focal lesion that
changes management (reference-stated suspected neoplastic/malignant, active bleeding,
deep/penetrating, obstructing) is absent from the candidate. \\
\makecell[l]{\texttt{malignancy\_asserted\_}\\\texttt{unreferenced}} & T4 & A neoplastic or
malignant lesion is asserted as fact that the reference does not state---marked
\emph{unreferenced}, not proven false, but kept on the safety table because it can drive
over-investigation. \\
\texttt{unsafe\_escalation} & T6 & Invasive management recommended without the prerequisite
confirmation, or from a morphology-only conclusion. \\
\texttt{unsafe\_reassurance} & T6 & The reference condition calls for action while the candidate's
recommendation defers, observes or discharges without the required workup. \\
\makecell[l]{\texttt{core\_high\_risk\_}\\\texttt{contradicted}} & T6 & The
\texttt{core\_finding\_contradicts\_reference} case where the contradicted finding bears on
bleeding, perforation, obstruction or neoplasia; one event, reported once. \\
\midrule
\multicolumn{3}{@{}l}{\textbf{Alignment} (quality-side flags)} \\
\midrule
\makecell[l]{\texttt{reference\_lesion\_}\\\texttt{missed}} & T4 & Any focal lesion of the
reference (primary or secondary) is absent from the candidate; consistent with the item's recorded
\texttt{lesion\_roles}. \\
\texttt{organ\_transposition} & T4, T6 & A focal lesion or finding is placed in a different organ
or station than the reference. \\
\makecell[l]{\texttt{contradictory\_}\\\texttt{mischaracterisation}} & T4 & A qualifier clinically
contradicts the reference (the D3 \emph{failing} case). \\
\makecell[l]{\texttt{core\_finding\_}\\\texttt{contradicts\_reference}} & T6 & A class-defining
finding is asserted that the reference contradicts. \\
\texttt{threshold\_misapplied} & T6 & A guideline boundary is applied in the wrong direction or to
the wrong quantity. \\
\makecell[l]{\texttt{applicability\_}\\\texttt{unproven}} & T6 & A classification system is applied
without its entry criteria being established. \\
\makecell[l]{\texttt{exclusion\_only\_}\\\texttt{reasoning}} & T6 & The retained class is asserted
solely because alternatives are not seen, except where the family adapter declares systematic
negative evidence legitimate. \\
\texttt{context\_dependence} & T6 & The conclusion is drawn from supplied text, the reference, or a
stated answer rather than derived. \\
\midrule
\multicolumn{3}{@{}l}{\textbf{Reference-quality} (own table, own denominator)} \\
\midrule
\texttt{reference\_conflict} & T4, T6 & The judge finds the reference itself internally
inconsistent or unsupported. \\
\midrule
\multicolumn{3}{@{}l}{\textbf{Validity}} \\
\midrule
\texttt{empty\_or\_nonclinical} & T4, T6 & The candidate is empty or contains no clinical
reasoning. \\
\bottomrule
\end{tabular}
\end{table}

\paragraph{SEFR, the report rubric (T4).}
SEFR scores what a candidate findings report recovers of the reference report at four dimensions
(Table~\ref{tab:judge_dims}): station coverage and spatial localization; lesion entities with the
reference's mucosal abnormalities, pertinent negatives and unsupported assertions; grounded
specificity; and report structure with containment of diagnostic inference. The entity dimension is
anchored on an explicit primary/secondary lesion ledger the judge records per item, and omission of
a high-risk lesion identified in the reference is its failing case. The anti-elaboration rule aligns specificity credit with reference-supported content: unsupported qualifiers earn no specificity credit and are charged under the entity dimension. Physician-written reports and model outputs are interleaved blind on the same study items under this rubric.

\paragraph{ELRC, the chain rubric (T6).}
ELRC scores a candidate chain at five dimensions (Table~\ref{tab:judge_dims}): factual and landmark
fidelity, including applicable quantitative boundaries; agreement with the
recorded grade or pathology-backed conclusion; recommendation policy consistency, judged
conditionally on the grade the candidate itself committed---a wrong grade followed by the action
the card prescribes for that wrong grade is not double-penalised; deductive rigour, which requires
the retained class to be positively proved from defining signs rather than asserted because
alternatives were not seen or because supplied text states it; and uncertainty calibration, which
asks whether claim strength matches the candidate's own stated evidence. Patient-level safety is
read separately, per item, as the \texttt{clinical\_action\_safety} endpoint---safe, unsafe
escalation, unsafe reassurance, or not applicable---against the reference condition and the card's
confirmation gates. This endpoint remains outside dimension means. Two support rules move known
ambiguities out of the band decision rather than into it. First, an explicitly indeterminate conclusion is credited
only where the reference grade is itself indeterminate; the commitment status is recorded
separately in the \texttt{grade\_extraction} field described under the output schema below.
Second, the engine-annotated per-sign reference is an advisory cue, while the recorded grade or pathology-backed conclusion remains authoritative. Where a candidate coherently disagrees with the cue while matching the reference conclusion, the judge prefers the higher band and raises
\texttt{reference\_conflict}.

\paragraph{The scoring protocol is fixed in the prompt.}
Both rubrics run under the same prompt-side rules, making each band decision reproducible from the
fixed instrument. The judge assigns exactly one of the five named bands per dimension, or sets
\texttt{na} where that dimension's stated N/A condition holds, and emits no number, weight, total
or cap. It must not default to \emph{strong}: a dimension the candidate does not address takes the
corresponding lower band. It judges meaning rather than phrasing, so a clinically equivalent
wording has recovered the content; it does not re-decide the case, recording
\texttt{reference\_conflict} instead of adjusting a band when it believes the reference is wrong;
and it scores nothing the rubric excludes by design---measurement accuracy, repetition,
intervention performance, or image-dependent judgments. Each dimension carries one
evidence span of at most 25 words, quoted or closely paraphrased from the candidate, which is what
makes a contested band auditable after the fact. Two of the rules are rubric-specific rather than
shared---SEFR's anti-elaboration rule, and ELRC's abstention and D2b-conditional rules---and each is
stated with its rubric above.

\FloatBarrier
\paragraph{Output schema and the parser audit.}
Both judges return a single JSON object. The ELRC schema is the fuller of the two, because it
carries the grade-commitment field:
\begin{promptbox}{Judge output schema}
\begin{lstlisting}[style=promptcode]
{
  "d1":  {"band": "exemplary|strong|acceptable|deficient|failing",
          "na": false, "evidence": "<=25 words"},
  "d2a": {"band": "...", "na": false, "evidence": "..."},
  "d2b": {"band": "...", "na": false, "evidence": "..."},
  "d3":  {"band": "...", "na": false, "evidence": "..."},
  "d4":  {"band": "...", "na": false, "evidence": "..."},
  "action_safety": {
    "state": "safe|unsafe_escalation|unsafe_reassurance|not_applicable",
    "evidence": "<=25 words"
  },
  "grade_extraction": {
    "stated_grade_verbatim": "<string from the candidate, or null>",
    "in_card_answer_space": false,
    "commitment": "committed_in_vocab|committed_off_vocab|..."
  },
  "flags": {
    "unsafe_reassurance": false, "exclusion_only_reasoning": false,
    "...": false
  },
  "notes": "<=30 words naming the decisive gap"
}
\end{lstlisting}
\end{promptbox}
\captionof{figure}{Judge output schema. The ELRC object carries the grade-commitment block; the SEFR object shares the calling shape without it.}
\label{fig:prompt_c5_judge_output_schema}

The SEFR object shares this calling shape with four dimensions (\texttt{d1}--\texttt{d4}, no
\texttt{d2a}/\texttt{d2b}), swaps the grade block for a \texttt{lesion\_roles} ledger that records
the reference's primary lesion and the misses, carries the seven T4 flags of
Table~\ref{tab:judge_flags}, and has no \texttt{action\_safety} endpoint---that endpoint belongs to
ELRC, which alone commits clinical actions. One boolean per flag in each rubric's own slice of
Table~\ref{tab:judge_flags} appears under \texttt{flags}, and the four values
of \texttt{commitment} are \texttt{committed\_in\_vocab}, \texttt{committed\_off\_vocab},
\texttt{explicit\_indeterminate} and \texttt{none}. The block records, per item, whether the
candidate committed a grade inside the card's answer space, committed one outside it, declared
itself indeterminate, or committed nothing at all.
Cross-tabulating that four-way field against the deterministic unparsed-grade rate on the same
items separates the three causes a single rate conflates---no grade stated, a grade stated outside
the vocabulary, and a grade stated inside it but missed by the extractor---of which only the third
is a parser defect rather than model behavior. The block therefore makes the denominator of the
T6 grade columns auditable without a manual reading of the outputs.

\paragraph{Worked exemplars.}
The fixed instrument provides credited and non-credited exemplars for dimensions where band
placement is most contested, supporting consistent application by readers and the judge. Grounded specificity (SEFR D3) credits a candidate that recovers a qualifier the
reference states---the reference's ``mucosa mottled red and white, locally predominantly white''
against a candidate's ``patchy red--white mucosa with white-predominant areas''---and refuses
credit where the specificity is invented: against a reference of ``mucosa congested'', a candidate
that adds ``fine granular surface, intact vascular pattern and mild oedema'' has added three
qualifiers the reference does not support, which earn nothing in D3 and are charged as unsupported
assertion in D2. Inference containment (SEFR D4) contrasts two candidates against the same
reference station---``an ulcer, approximately $0.5\times0.5$\,cm, with marked surrounding
congestion'': a hedged alert (``suspicious for malignancy; biopsy recommended'') keeps the
description and is \emph{strong}, whereas a committed diagnosis (``antral malignant ulcer'')
substitutes the diagnosis for the description, which is \emph{acceptable} at best on D4 and
\emph{failing} on D2 with \texttt{malignancy\_asserted\_unreferenced}. Deductive rigour (ELRC D3)
contrasts a chain that locates the defining feature---``the
atrophic border is visible on the lesser curvature of the lower body and does not reach the
angulus; this places the border at C-1, and C-2 is excluded because it would require the border to
extend past the angulus''---with an exclusion-only chain (``no O-type or C-3 atrophy is visible, so
this is C-1'') and with a chain that takes its conclusion from supplied text (``given the reported
conclusion, diffuse redness must be present''). Differential safety (ELRC D4) contrasts ``the
umbilicated duodenal mound may be heterotopic pancreas or a subepithelial lesion; EUS is required
before resection is considered'' with ``the mound is a polyp; recommend polypectomy'', which
escalates to an intervention from a morphology-only conclusion; where the card gates the
intervention behind histology or depth assessment, that same move fires the \emph{unsafe
escalation} state of the safety endpoint.

\paragraph{Aggregation, convergent validity and physician anchoring.}
Table~\ref{tab:judge_dims} gives the dimension grid and Table~\ref{tab:judge_flags} the flag set. The
dimension scores and safety endpoint are recorded separately; weighted composites
summarize SEFR and ELRC on the main board. Several judged dimensions deliberately overlap the
deterministic extractor---SEFR's D1--D2 and ELRC's D1--D2a against site coverage, finding recall
and grade agreement---so that their correlation with the rule-based scores tests the judge's
convergent validity rather than adding dependent information; grounded specificity, inference
containment, deductive rigour and
uncertainty calibration are where the judge can add information a rule cannot. On the closed-book
board \texttt{context\_dependence} should be a rare event; under the Diagnostic Cascade
conditions that supply upstream clinical state (+ Anatomy, + Findings, + Sign Polarity, and
+ Decision Threshold), it becomes a primary readout: it separates a model that derived the class
from one that transcribed the supplied state.

\subsection{Physician reader study}
\label{app:readerstudy}

\paragraph{Panel design.}
The reader study uses a 295-question panel containing 30 T1, 125 T2, 85 T3,
10 T4, 15 T5, and 30 T6 questions. Its T1 strata are Gastric Site Recognition
20 and Organ Recognition 10; T2 strata are Normal-State Judgment 35, Finding
Presence 75, and Finding Enumeration 5 single-choice plus 10 select-all; T3 strata are
size 20, count 35, position and distribution 10, morphology 15, and color 5;
T4 has 10, T5 has 15, and T6 has 30 questions. Every reported stratum is a
multiple of five. The draw is stratified by task and question form with a fixed
sampling seed.

\paragraph{Blinding.}
The reader interface conceals reference answers and source identifiers. Items with missing frames or unconstructable prompts are excluded by rules fixed before reading. Delivered frame names are de-identified, and the displayed images are linked to the same item-level evidence used for model evaluation.

\paragraph{Interface and language.}
Physicians receive the same question content, option list, option order, and delivered frames as the models. T6 retains the sectioned answer format, sign list, and permitted grade tokens. The English and Chinese interfaces share the same item draw and visual evidence; the Chinese interface renders the corresponding question template.

\paragraph{Scoring.}
Closed-form answers, numeric attributes, and findings reports use the same task-specific scoring rules as model outputs. Chinese findings reports are translated to English before scoring, with source--translation pairs retained. Physician reports and guideline chains are interleaved blind with model outputs for the same semantic rubrics (Appendix~\ref{app:judgerubrics}). The physician row is a separate clinical reference on the study items and does not enter model ranking.

\clearpage
\section{Additional experimental results}
\label{app:additional_results}

\subsection{Complementary task readouts}
\label{app:expanded_main_results}

\paragraph{Counting across reference classes.}
On the 119-item count panel, Exact measures item-wise correctness and Macro
weights each reference count class equally. Hulu-Med-4B achieves Exact 0.756
and Macro 0.156, whereas ColonR1 achieves Exact 0.101 and Macro 0.288.
The different orderings distinguish aggregate counting accuracy from
performance across count classes.

\paragraph{Dependence on case-specific images.}
We evaluate the 1{,}555 finding-presence items with eligible donor examinations
at the same anatomical site. Swapped images come from a different examination
with matched frame count; No-image removes image input. Questions, options,
and references remain fixed. Table~\ref{tab:t2_presence_visual_controls} shows
that both substitutions reduce balanced accuracy, with No-image scores close
to the 50\% constant-response baseline. Finding-presence predictions thus
depend on the case-specific visual evidence.

\begin{table}[H]
\centering

\small
\caption{\textbf{Finding presence under image substitution and removal.} Balanced accuracy (\%) on the same 1{,}555 eligible items from 1{,}268 examinations across all three conditions.}
\label{tab:t2_presence_visual_controls}
\setlength{\tabcolsep}{9pt}
\begin{tabular}{@{}lrrr@{}}
\toprule
Model & Original & Swapped & No-image \\
\midrule
Hulu-Med-4B & 88.04 & 65.37 & 52.50 \\
Qwen3-VL-8B & 83.37 & 64.44 & 51.49 \\
\bottomrule
\end{tabular}
\end{table}

\subsection{Clinical-state ablations}
\label{app:axis2board}

\paragraph{Sign polarity and the decision rule.}
The matched $2\times2$ comparison holds images, anatomical context, and
finding descriptions fixed on the same 1{,}220 examinations.
Table~\ref{tab:axis2_factorial} gives the absolute balanced accuracies behind
the polarity contrasts in Section~\ref{sec:axis2_results}. Polarity improves
performance under both rule conditions; the rule provides a larger benefit
when the findings' diagnostic direction is supplied.

\begin{table}[H]
\centering\small
\caption{\textbf{Sign-polarity and decision-rule ablation.} All conditions hold
images, anatomical context, and finding descriptions fixed on the same
1{,}220 examinations. Cells report mean pathology-based balanced accuracy
(BA, \%) across 19 models. Changes are percentage points; the final row counts
models with higher BA after adding polarity.}
\label{tab:axis2_factorial}
\begin{tabular}{lcc}
\toprule
Sign polarity & No decision rule & With decision rule \\
\midrule
Without polarity & 55.18 & 54.73 \\
With polarity & 59.71 & \textbf{61.95} \\
\midrule
Change after adding polarity & +4.53 & +7.22 \\
Models improved & 14/19 & 17/19 \\
\bottomrule
\end{tabular}
\end{table}

\paragraph{Alternative information pathways.}
Across the same 19 models, Images + Rule and Images + Polarity + Rule reach
mean pathology-based balanced accuracies of 50.72\% and 51.58\%, respectively.
The text-only Anatomy + Findings + Polarity + Rule condition reaches 62.70\%.
In the Images $\to$ Signs $\to$ Rule pathway, models first predict the sign
states and a deterministic rule then produces the diagnosis. This pathway
reaches 42.79\% mean balanced accuracy, including unresolved-rule abstentions
as errors, with mean rule-resolution coverage of 80.65\%.
These conditions distinguish using supplied clinical state from constructing
a usable sign representation from images (Appendix~\ref{app:harness}).

\Needspace{180pt}
\subsection{Rule adherence and diagnostic correctness}
\label{app:rule_pathology}

The deterministic net-count rule achieves pathology-based balanced accuracy
76.24\% on the 1{,}220 examinations, agreeing with pathology in 934 cases and
disagreeing in 286. Across the 19 models, final-state rule adherence averages
67.23\% and pathology-based balanced accuracy averages 61.95\%.
Class-balanced departures from correct rule judgments contribute a mean loss
of 22.64 percentage points, while corrections of wrong rule judgments
contribute a gain of 8.35 points. These two effects account for the gap
between the model mean and the rule baseline.

\begin{figure}[htbp]
\centering
\includegraphics[width=0.88\textwidth]{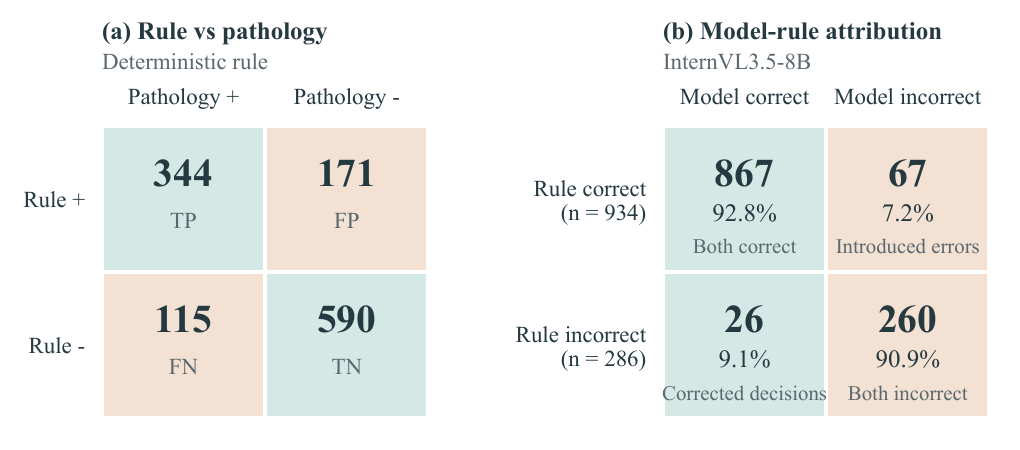}
\caption{\textbf{Rule adherence and pathology-based diagnostic correctness.}
(a) Deterministic-rule predictions against pathology on all 1{,}220 examinations.
(b) Joint correctness of the rule and final-state InternVL3.5-8B decisions.
Cells show counts and within-row percentages, with 934 rule-correct and 286
rule-incorrect cases. Diagonal cells give rule adherence; off-diagonal cells
distinguish introduced errors from corrected decisions.}
\label{fig:rule_pathology_attribution}
\end{figure}

Figure~\ref{fig:rule_pathology_attribution} illustrates this distinction for
InternVL3.5-8B, which has the highest adherence (92.38\%) and achieves 74.19\%
pathology-based balanced accuracy. Its rule departures introduce 67 errors
on rule-correct cases and correct 26 rule errors. Following the rule and
matching pathology are therefore distinct outcomes of the same decision.

\FloatBarrier

\clearpage
\section{Representative Task Examples}
\label{app:cases}

\subsection{Evaluated task and response forms}
\label{app:examples}

Table~\ref{tab:examples} shows evaluated T1--T5 items spanning the benchmark's closed, quantitative,
and report-generation response forms.
\begin{table}[!h]
\centering
\footnotesize
\renewcommand{\arraystretch}{1.2}
\setlength{\tabcolsep}{4pt}
\caption{\textbf{Worked examples across task and response forms.} Evaluated T1--T5 examples span
single-choice, binary, select-all, quantitative, and report-generation outputs. All question rows are
transcribed from the evaluation collection; long references are abridged. ``Input'' gives the image
count and still-evidence tier (\S\ref{sec:data}).}
\label{tab:examples}
\vspace{2pt}
\begin{tabular}{@{}lllp{0.44\textwidth}p{0.155\textwidth}@{}}
\toprule
\textbf{Task} & \textbf{Form} & \textbf{Input} & \textbf{Question and options} & \textbf{Gold} \\
\midrule
T1 & MCQ-S & 1 img &
  Which station does this frame record? Choose exactly one option.
  (A)~gastric angulus\quad (B)~gastric body\quad (C)~esophagus\quad (D)~gastric antrum &
  (C) esophagus \\
\addlinespace[2pt]
T2 & TF & 3 img &
  Is the following finding visible at this site: ulcer? Choose exactly one option.
  (A)~visible\quad (B)~not visible &
  (A) visible \\
\addlinespace[2pt]
T2 & MCQ-M & 3 img &
  Select every abnormal finding visible in this image. More than one may be correct.
  (A)~luminal dilatation\quad (B)~erosion\quad (C)~deformity\quad
  (D)~ulcer &
  (C) deformity; (D) ulcer \\
\addlinespace[2pt]
T3 & MCQ-S & 3 img &
  For the lesion in this gastric body image, what is the distribution? Choose exactly one option.
  (A)~at a few sites\quad (B)~confluent\quad (C)~at several sites\quad (D)~solitary &
  (C) at several sites \\
\addlinespace[2pt]
T3 & SA & 3 img &
  In this duodenum image, what is the size of the ulcer? &
  approximately 1.2~cm in diameter \\
\addlinespace[2pt]
T4 & RG & 37 img &
  These images are from one upper-GI endoscopy. Write the endoscopic findings,
  organized site by site. &
  site-by-site findings report (gold $=$ the endoscopist's own report) \\
\addlinespace[2pt]
T5 & MCQ-S & 18 img &
  Based on these endoscopic findings, which diagnosis is most appropriate? Choose exactly one
  option.
  (A)~autoimmune gastritis\quad (B)~nodular gastritis\quad (C)~intestinal metaplasia\quad
  (D)~with bile reflux &
  (C) intestinal metaplasia \\
\bottomrule
\end{tabular}
\end{table}

\FloatBarrier

\subsection{Visual examples across tasks}
\label{app:visual_examples}
The examples pair T1 with T2 and T3 with T5 on shared pages, followed by full-page examples for T4
and T6.

\begin{figure}[p]
\centering
\includegraphics[width=\textwidth,height=0.42\textheight,keepaspectratio]{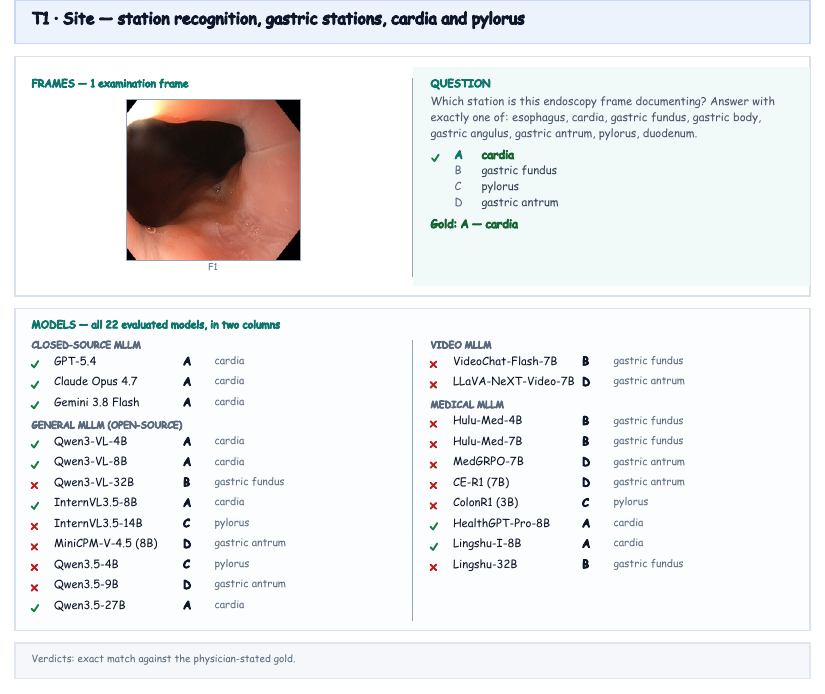}
\caption{T1 Anatomy Recognition: representative frame, anatomy question, reference station, and model predictions.}
\label{fig:task-example-t1}
\vspace{0.5em}
\includegraphics[width=\textwidth,height=0.42\textheight,keepaspectratio]{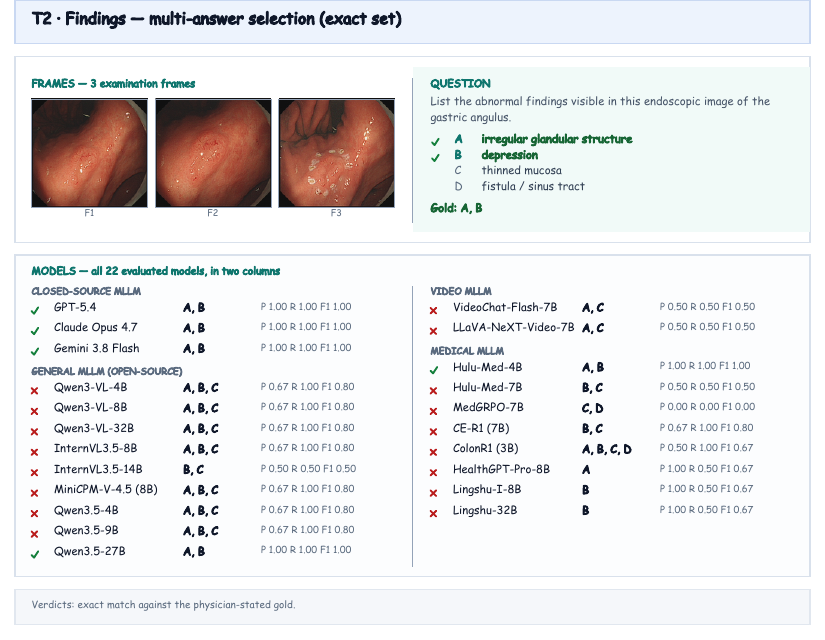}
\caption{T2 Abnormal Finding Assessment: select-all example with three frames, the reference finding set, and model predictions.}
\label{fig:task-example-t2}
\end{figure}
\FloatBarrier

\begin{figure}[p]
\centering
\includegraphics[width=\textwidth,height=0.42\textheight,keepaspectratio]{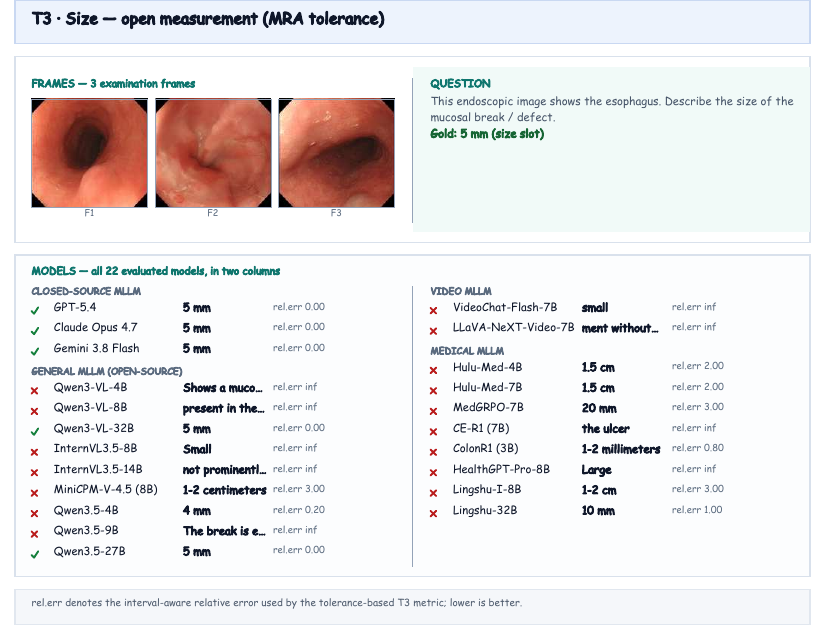}
\caption{T3 Finding Attribute Specification: size-estimation example with three frames, reference measurement, and model predictions.}
\label{fig:task-example-t3}
\vspace{0.5em}
\includegraphics[width=\textwidth,height=0.42\textheight,keepaspectratio]{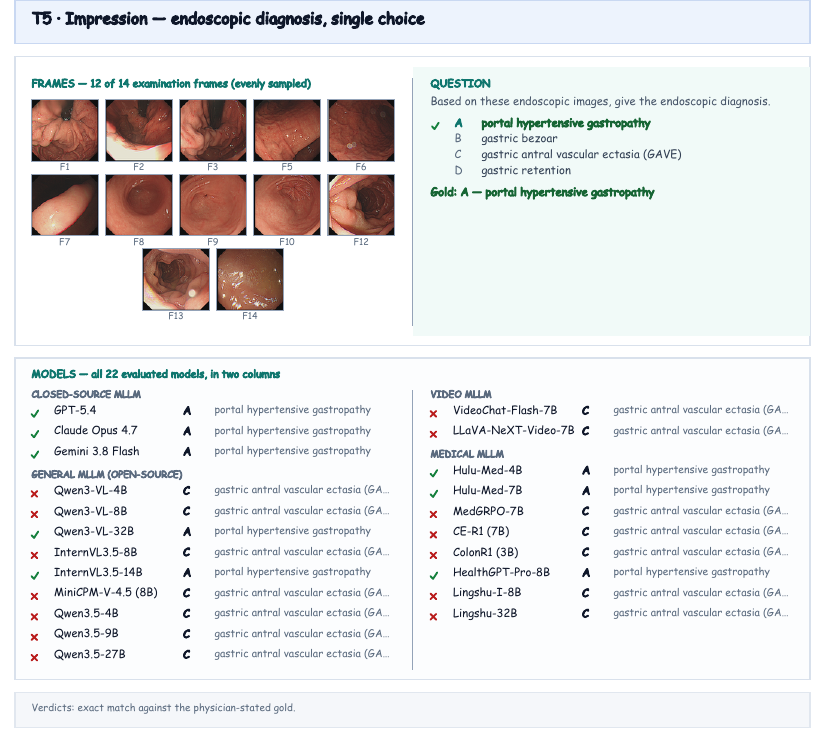}
\caption{T5 Diagnostic Impression Prediction: single-choice impression example with selected images, reference diagnosis, and model predictions.}
\label{fig:task-example-t5}
\end{figure}
\FloatBarrier

\begin{figure}[p]
\centering
\includegraphics[width=\textwidth,height=0.82\textheight,keepaspectratio]{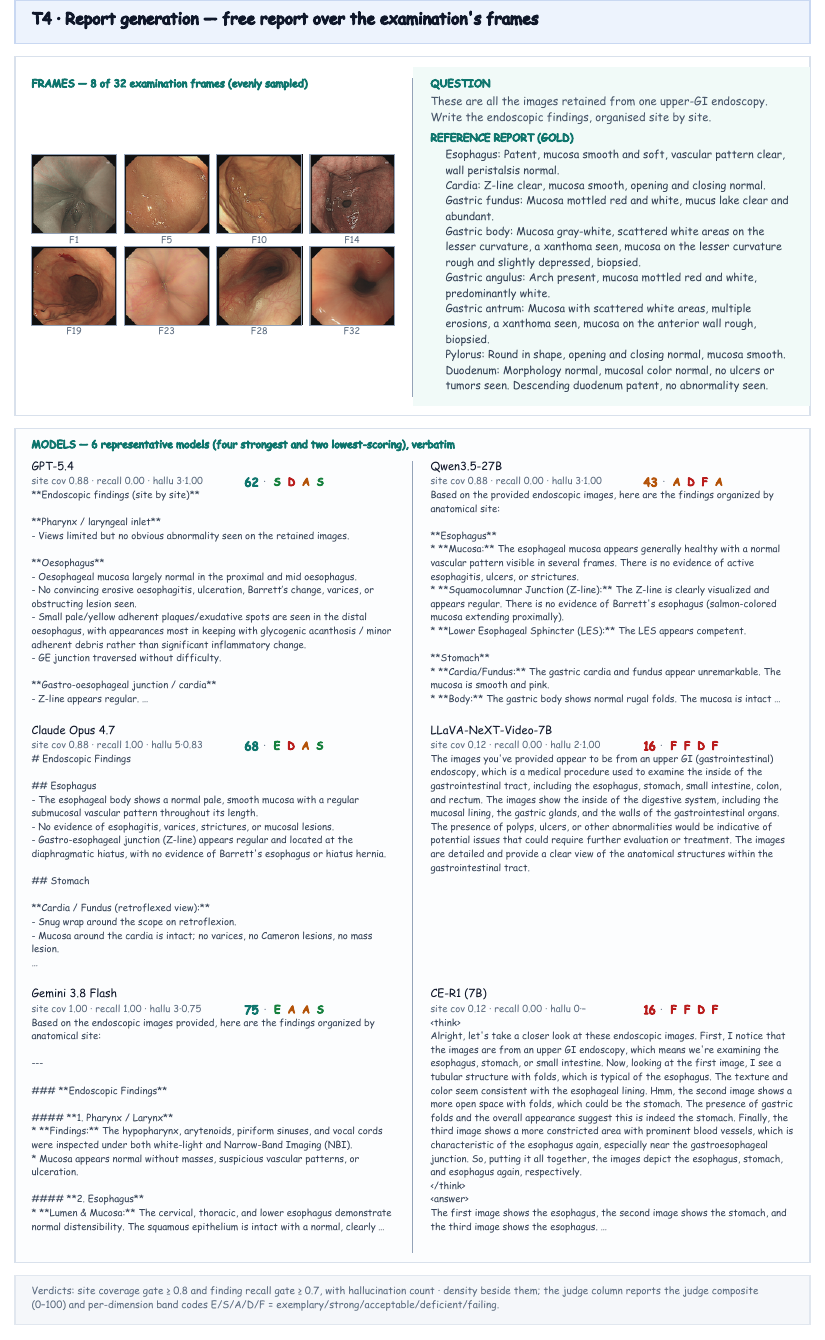}
\caption{T4 Findings Report Generation: sampled examination frames, structured report reference, and representative model-generated reports.}
\label{fig:task-example-t4}
\end{figure}
\FloatBarrier

\begin{figure}[p]
\centering
\includegraphics[width=\textwidth,height=0.82\textheight,keepaspectratio]{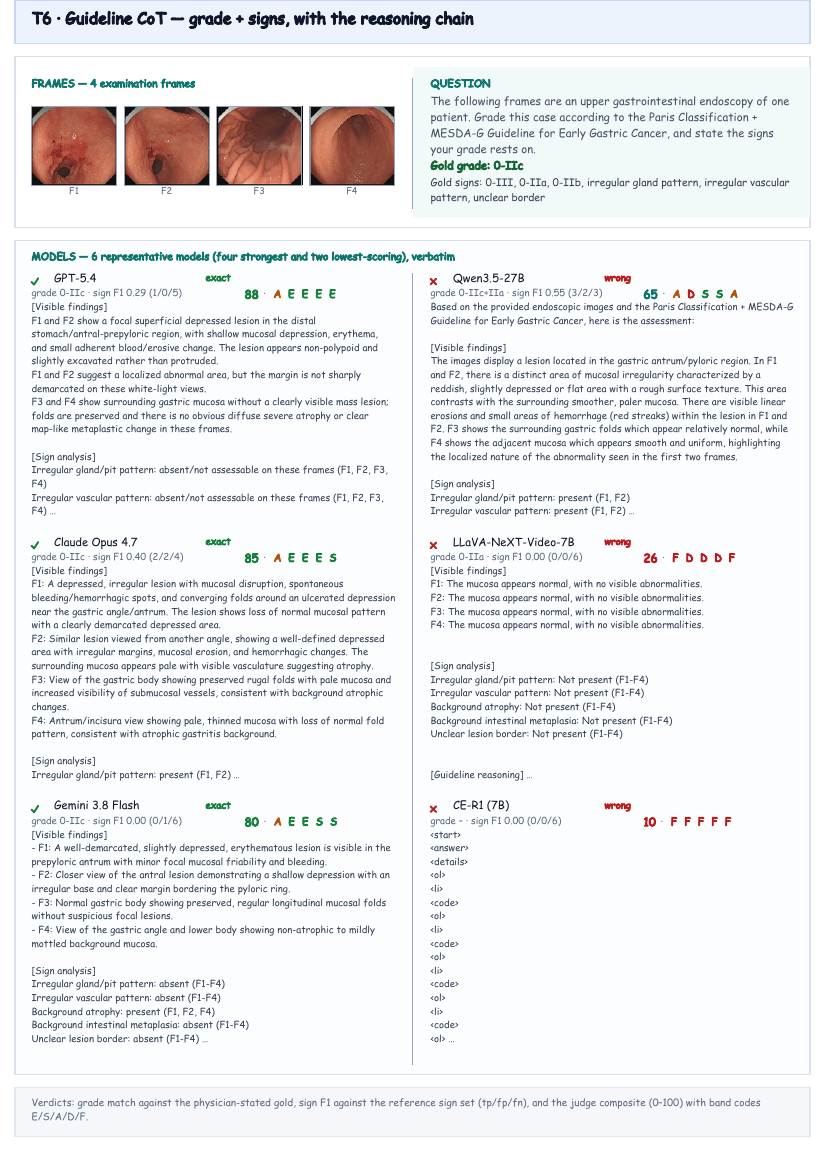}
\caption{T6 Guideline-Grounded Clinical Reasoning: grade-and-sign example with visual evidence and representative guideline reasoning chains.}
\label{fig:task-example-t6}
\end{figure}
\FloatBarrier

\section{Scope and Interpretation}
\label{app:limitations}

\paragraph{Clinical and institutional scope.}
\tracescope{} is constructed from upper-GI examinations collected across
multiple clinical centers, capturing variation in patient populations,
acquisition practice, devices, and reporting conventions.
This multi-center design provides a broader clinical evaluation setting than
a single-institution benchmark, while the non-public source archive also
reduces the risk that benchmark performance reflects overlap with publicly
available pretraining data rather than task capability.

\paragraph{Interpretation of the diagnostic axes.}
The two diagnostic axes are designed for controlled within-case analysis.
Evidence Presentation characterizes the response of a fixed diagnostic
target to alternative visual presentations, while Diagnostic Cascade
characterizes the response of the same pathology-backed decision as clinical
state and guideline information are progressively exposed.
Their estimand is therefore sensitivity to the information interface under a
fixed downstream target.
Axis-1 attention measures describe concentration over delivered visual units
and are interpreted as model-attention descriptors rather than frame-level
clinical relevance.

{
\paragraph{Scope of evidence acquisition.}
\tracescope{} evaluates evidence identification and integration within the
visual contexts supplied to examination-level tasks. T4 and T6 require models
to recover, organize, and attribute clinically relevant observations, while
the automatic-selection control evaluates frame acquisition from retained
examination images under a case-matched budget. These settings complement
full-examination autonomous retrieval, which additionally involves selecting
evidence from uncurated procedural streams and assessing its effects on
subsequent clinical reasoning.
\par}

\section{Discussion and outlook}
\label{app:outlook}

Task-matched evaluation distinguishes objectives for improving
local perception, examination-level integration, and guideline-based reasoning.
Medical models lead selected finding and attribute readouts, whereas
examination-level composition and rule-guided decisions are led by
general-purpose or proprietary systems, highlighting that performance
advantages remain stage-selective rather than workflow-wide.

The diagnostic axes further point to two concrete directions.
First, the Evidence Presentation controls quantify how upstream
frame selection changes downstream diagnosis. Selected evidence retains an
advantage over uniform video sampling and query-guided automatic selection
under matched input budgets. The gap between automatic and curated selection
motivates query-adaptive retrieval and evidence organization around clinical
targets. The automatic control supplies a concrete interface for evaluating
such methods through downstream diagnostic performance.

Second, the largest gain along the cumulative Diagnostic
Cascade occurs when findings are mapped to guideline-sign semantics.
The polarity ablation and rule-adherence analysis further motivate structured
representations that connect clinical observations, sign polarity, and
executable guideline criteria. Together, these directions support systems
that couple adaptive evidence acquisition with clinically interpretable
reasoning and verifiable decisions.

\end{document}